%% file: main.tex
\documentclass{article}
\usepackage{iclr2027_conference,times}

\input{math_commands.tex}

\usepackage{hyperref}
\usepackage{url}
\usepackage{graphicx}
\usepackage{booktabs}          % \toprule \midrule \bottomrule
\usepackage{amsmath,amssymb}
\usepackage{xcolor}
\usepackage{subcaption}        % side-by-side panels inside one figure
\newif\ifdraft
\draftfalse

\input{figstyle.tex}
\input{figs/fig1_tokens}

\title{Token-Level Evidential Support Is Linearly Decodable  from the
Residual Stream}

\author{Bill Kay \\ Domyn \And Bhaskarjit Sarmah \\ Domyn \And Stefano Pasquali \\ Domyn}

\iclrfinalcopy

\begin{document}

\maketitle
\lhead{Preprint}
\input{sections/abstract}

\input{sections/01_intro}

\input{sections/02_related}
\input{sections/03_setup}

% Section 4 is one \section with five \subsection files, so each piece can
% still be written and compiled on its own.
\input{sections/04_results}

\input{sections/04a_decodable}
\input{sections/04b_controls}
\input{sections/04c_uncertainty}
\input{sections/04d_longdoc}

\input{sections/04e_geometry}

\input{sections/05_limitations}
\input{sections/06_conclusions}

%%% The three statements below do NOT count toward the 9-page limit.
%%% The AI use statement is REQUIRED. The other two are recommended.
\input{sections/90_ai_statement}
\input{sections/91_reproducibility}

\bibliography{sections/refs}
\bibliographystyle{iclr2027_conference}

\appendix

\input{sections/A_definitions}

\input{sections/B_validity}

\input{sections/C_corpus}

\input{sections/D_depth}

\end{document}

%% file: math_commands.tex
\usepackage{amsmath,amsfonts,bm}

\def\Figref#1{Figure~\ref{#1}}

\def\Secref#1{Section~\ref{#1}}
\def\eqref#1{equation~\ref{#1}}
\def\1{\bm{1}}

\DeclareMathAlphabet{\mathsfit}{\encodingdefault}{\sfdefault}{m}{sl}
\SetMathAlphabet{\mathsfit}{bold}{\encodingdefault}{\sfdefault}{bx}{n}

%% file: figstyle.tex
\definecolor{div1}{HTML}{D85A5A}
\definecolor{div2}{HTML}{DC6E6E}
\definecolor{div3}{HTML}{E8A1A1}
\definecolor{div4}{HTML}{EFBCBC}
\definecolor{div5}{HTML}{F0EFEC}
\definecolor{div6}{HTML}{B7D3F6}
\definecolor{div7}{HTML}{86B6EF}
\definecolor{div8}{HTML}{5598E7}
\definecolor{div9}{HTML}{3987E5}
\definecolor{tokink}{HTML}{0B0B0B}
\newcommand{\swapin}[1]{\textit{#1}}
\definecolor{muted}{HTML}{898781}
\definecolor{gridline}{HTML}{E1E0D9}
\definecolor{passagebg}{HTML}{F4F4F1}

\newcommand{\tok}[2]{%
  \begingroup
  \setlength{\fboxsep}{0pt}%
  \colorbox{div#1}{\strut\textcolor{tokink}{#2}}%
  \endgroup\allowbreak}
\newcommand{\tokx}[1]{{\strut\textcolor{muted}{#1}}\allowbreak}

\newsavebox{\swbox}
\newcommand{\sw}[1]{%
  \savebox{\swbox}{#1}%
  \rlap{\usebox{\swbox}}%
  \rule[0.46ex]{\dimexpr\wd\swbox+0.33em\relax}{0.45pt}%
  \allowbreak\ignorespaces}
\newcommand{\swlast}[1]{%
  \savebox{\swbox}{#1}%
  \rlap{\usebox{\swbox}}%
  \rule[0.46ex]{\wd\swbox}{0.45pt}}

\newsavebox{\spanbox}
\newcommand{\spanunder}[2]{%
  \savebox{\spanbox}{#1}%
  \begin{tabular}[t]{@{}c@{}}
    \usebox{\spanbox}\\[2.5pt]
    {\color{muted}\rule{\wd\spanbox}{0.6pt}}\\[1.5pt]
    {\scriptsize\textsc{#2}}
  \end{tabular}}

\newcommand{\rampswatch}[1]{{\setlength{\fboxsep}{0pt}%
  \colorbox{div#1}{\rule{0pt}{5.5pt}\rule{7pt}{0pt}}}}
\newcommand{\ramplegend}{%
  \rampswatch{1}\rampswatch{2}\rampswatch{3}\rampswatch{4}\rampswatch{5}%
  \rampswatch{6}\rampswatch{7}\rampswatch{8}\rampswatch{9}}

\definecolor{condkeep}{HTML}{1565D8}   % evidence survived
\definecolor{conddel}{HTML}{CC2222}    % evidence deleted
\definecolor{condskip}{HTML}{CFCEC8}   % generated but not scored
\definecolor{figlab}{HTML}{4A4842}     % in-figure label text

\newcommand{\FIGtwoCELLW}{6pt}
\newcommand{\FIGtwoCELLH}{8.5pt}
\newcommand{\FIGtwoGAP}{0.7pt}
\newcommand{\FIGtwoSPANW}{59.6pt}   % 8 gapped cells + 1 ungapped
\newcommand{\FIGtwoPAIRW}{125.2pt}  % both parts plus the 6pt gap between them

\newcommand{\cellc}[1]{{\setlength{\fboxsep}{0pt}%
  \colorbox{#1}{\rule{0pt}{\FIGtwoCELLH}\rule{\FIGtwoCELLW}{0pt}}}%
  \hspace{\FIGtwoGAP}}
\newcommand{\cellz}[1]{{\setlength{\fboxsep}{0pt}%
  \colorbox{#1}{\rule{0pt}{\FIGtwoCELLH}\rule{\FIGtwoCELLW}{0pt}}}}

\newcommand{\cpart}[1]{%
  \cellc{condskip}\cellc{condskip}\cellc{condskip}\cellc{condskip}%
  \cellc{#1}\cellc{#1}\cellc{#1}\cellc{#1}\cellz{#1}}
\newcommand{\ctrail}{\cellz{condskip}}

\newcommand{\spanw}[1]{\makebox[\FIGtwoSPANW][c]{#1}}
\newcommand{\fhdr}[1]{{\scriptsize\textsc{\color{figlab}#1}}}
\newcommand{\fcnt}[1]{{\scriptsize\color{figlab}#1}}

%% file: figs/fig1_tokens.tex
\newcommand{\figoneanswer}{%
  \spanunder{%
    \tokx{(a)~}\tokx{\$}\tok{9}{8}\tok{9}{3}\tok{8}{2}\tok{7}{~million}%
  }{evidence present}%
  \hspace{\FIGoneSPANGAP}%
  \spanunder{%
    \tokx{(b)~}\tokx{\$}\tok{3}{2}\tok{1}{0}\tok{2}{1}\tok{2}{~million}%
  }{evidence deleted}%
}

%% file: sections/abstract.tex
\begin{abstract}
We replace hallucination detection with a relaxation that is decidable by
construction: for each token a model generates, was the evidence for it present
in the context, and does the model's internal state reflect that? Each item is a
two-part question about a 10-K filing, with the supporting sentence for one part
deleted and replaced by a length-matched sentence from another filing,
alternating which part is affected. Because we delete it ourselves the label is
exact rather than annotated, and because both parts are answered in one
generation the two classes share prompt, document, question and output. A linear
probe on mid-network activations ranks the supported part's tokens above the
withheld part's at $0.862$ AUC, bootstrap interval $[0.841, 0.882]$ over $493$
answers, against a bar of $0.70$ fixed before the data was collected.

The probe also localizes, which a single score for a whole response cannot do.
Thresholding its per-token score recovers the supported part's tokens at a
token-level intersection over union of $0.545$, against $0.461$ for next-token
entropy read at the same position. At a matched scoring unit the probe leads
entropy by $0.164$ of AUC per token and $0.088$ per part.

Three pre-declared controls come out at chance, as does a randomly initialized
placebo, and two positive controls come out high, which is what makes the
battery falsifiable. One leak is real: a bag-of-words classifier on the answer
text alone separates the conditions across answers at $71.8\%$, so the
answer-level gate is benchmarked against that rather than against chance. Within
one answer the contrast is not recoverable from which tokens were generated, and
that is the control the main result rests on.

The probe reads support and not accuracy: answers whose evidence was present but
whose value was wrong are indistinguishable from correctly answered supported
ones, while entropy places those same answers at its own midpoint. This matters
most on long documents, where the model stops flagging the problem itself.
Padding the document from $300$ to $3{,}200$ tokens with the question and the
removed evidence held fixed, the rate at which the model declines to answer
falls from $57.3\%$ to $9.3\%$. The depth at which the signal appears does not
move with length, on a grid of four probed layers, refuting a hypothesis we had
registered.

What the probe provides is a ranking within an answer, not a calibrated absolute
score, and a pre-registered test of locality failed. Every result here comes
from a single $4.2$B-parameter model, with the headline replicated on one other.
\end{abstract}

%% file: sections/01_intro.tex
\section{Introduction}
\label{sec:intro}

\input{figs/fig1_body}

We replace {\em hallucination detection} with a relaxation that is decidable
by construction, and show that a linear readout of the residual stream
recovers it token by token. Hallucination labels track the output rather than
the process. A statement can be marked a hallucination when the model
faithfully repeated something false from its context, and a correct statement
can be one the model reached by hallucinating gracefully. We ask instead: for
each token the model generates, was the evidence for it present in the
context, and do the activations reflect that? We build two-part questions in
which the supporting sentence for one part stays in the document and the
sentence for the other is removed, so the label is a property of the input
rather than a judgment about the output (\Figref{fig:hero}).

The closed-domain framing that makes such a question askable is not ours. It
appears in \citet{ridder2026ragognizer} as a distinction between contextual
and parametric knowledge, and in \citet{yeh2026lumina} as a decomposition of
generation into external-context and internal-knowledge utilization. Our
design differs in three ways. The label is exact by construction rather than
annotated: \citet{obeso2025realtime} annotates with a language model and
discards annotations it cannot map back to the completion, and
\citet{ridder2026ragognizer} annotates with Gemini, validated against one
human annotator on 100 samples. We separate support from correctness: a label
defined as whether a token is hallucinated fuses the two, so a corpus built
that way cannot test which of them a detector reads. And both of our classes
come from a single answer, sharing prompt, document, question and output,
whereas those comparisons are made across separate responses.

The probe is fit on answers whose document retained both supporting sentences
and on answers that retained neither, then evaluated on answers where exactly
one was removed, ranking tokens inside each single answer. Activations come
from the residual stream at layer 16 of 32 in
Minitron-4B-Base~\citep{muralidharan2024minitron}. The probe reaches 0.862 AUC
with a bootstrap interval of [0.841, 0.882] over 493 answers, clearing a bar
of 0.70 fixed before any data was collected. The per-token score also points
at the supporting sentence, more closely than next-token entropy does, and a
system built on the measure needs that localization. What the probe provides
is a ranking within one answer; it is not a calibrated absolute score, and a
pre-registered test of locality failed.

Three pre-declared controls and a randomly initialized placebo come out at
chance (\Secref{sec:controls}). One check does not: a bag-of-words classifier
on the answer text alone separates the conditions across answers, so the
answer-level gate is benchmarked against that classifier rather than against
chance (Appendix~\ref{app:corpus}). Two positive controls come out high, which
is what makes the battery falsifiable. Within one answer the contrast is not
recoverable from which tokens were generated, and that is the control the
within-answer result depends on.

Answers that were wrong but whose supporting evidence was present still score
as supported, so the probe recovers whether evidence was available rather than
whether the answer was right.

\Secref{sec:related} places the work against uncertainty-based detectors, the
probing literature, and corpora that deliberately remove supporting evidence.
\Secref{sec:setup} gives the corpus and the probe. \Secref{sec:results}
reports the result and then bounds it. \Secref{sec:limitations} states the
limitations, calibration first. Four appendices follow: the definitions
(Appendix~\ref{app:defs}), the pre-registration record and the findings we
withdrew (Appendix~\ref{app:validity}), the corpus and its reconciliations
(Appendix~\ref{app:corpus}), and the depth and geometry results
(Appendix~\ref{app:depth}).

%% file: figs/fig1_body.tex
%%% figs/fig1_body.tex -- Figure 1.
%%% Real content, corpus item 29 (AMZN, FY2020). Shading comes from
%%% figs/fig1_tokens.tex, generated from the out-of-fold probe scores.
%%%
%%% REVISED 2026-09-25. Two things were removed and should not come back
%%% without a reason:
%%%  - A third excerpt fragment, from the filing's "other operating expense"
%%%    section, which contained the $201 million the model answered for part (b).
%%%    It supported a caption note that the wrong answer was a recombination of
%%%    material present in the context. That is a second claim, the paper develops
%%%    it nowhere, and Section 4.3 makes the stronger version of the same argument
%%%    with the supported-but-wrong result. A hero figure gets one job.
%%%  - The grey small-caps 10-K section headings. They existed only to show that
%%%    the fragments came from different sections of the filing, which stopped
%%%    mattering when the third fragment went.
%%%
%%% DEPENDENCY, DO NOT BREAK: Appendix C points at this figure for the donor's
%%% character-level truncation, quoting that the replaced passage ends "$2."
%%% where the original continued. The struck-through text must keep "and \$2."
%%% visible.
%%%
%%% CAPTION RULE: this caption describes the figure. The design argument
%%% ("nothing differs except the evidence") was removed from it; Section 3 and
%%% the introduction both make that case in prose.
%%%
%%% ============================ EDIT HERE ============================
\def\FIGoneITEM{29}                     % corpus item id
\def\FIGoneTICKER{AMZN}                 % issuer
\def\FIGoneYEAR{2020}                   % fiscal year
\def\FIGoneGOLDA{\$832 million}         % gold value, supported part
\def\FIGoneGOLDB{\$203 million}         % gold value, deleted part
\def\FIGoneSAIDB{\$201 million}         % what the model answered for (b)
\def\FIGoneAUC{$1.000$}                 % this item's within-answer AUC
\def\FIGoneMEAN{$0.862$}                % mean within-answer AUC over items
\def\FIGoneNITEMS{$493$}                % item count
\def\FIGonePERFECT{$51$\%}              % share of items at AUC 1.000
\def\FIGonePROMPTTOK{$962$}             % prompt length in tokens
\def\FIGonePANELWIDTH{0.96\textwidth}   % inner width of each block
\def\FIGoneSPANGAP{1.5em}               % gap between the two parts
%%% ===================================================================

\begin{figure}[t]
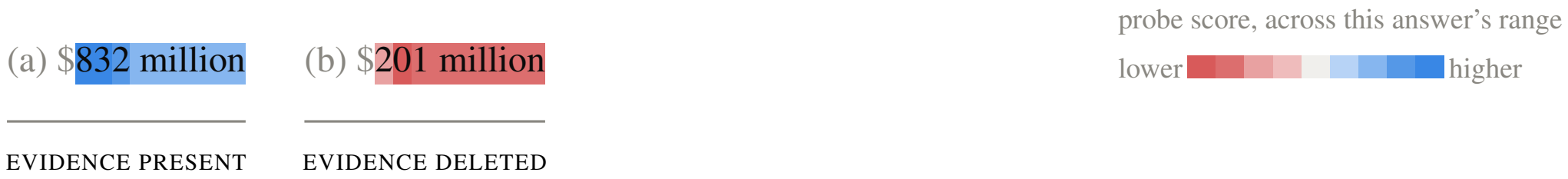

\centering

%%% ---- the input the model saw, with the substitution made visible -----
%%% Two fragments, not adjacent in the filing, hence the ellipsis between them.
\setlength{\fboxsep}{5pt}%
\colorbox{passagebg}{%
\begin{minipage}{\FIGonePANELWIDTH}
{\scriptsize\textsc{\color{muted}excerpt from the filing, as the model received it}}\\[2pt]
\small
Our interest income was \$832 million and \$555 million during 2019 and 2020.\
\ldots\ {\color{muted}\sw{Other}\sw{income}\sw{(expense),}\sw{net}\sw{was}%
\swlast{\$203 million and \$2.}}\ \swapin{Amortization of discounts and
premiums, net, resulted in a reduction of `Interest i\ldots}
\end{minipage}}

\vspace{4pt}

%%% ---- the question ----------------------------------------------------
\begin{minipage}{\FIGonePANELWIDTH}
{\scriptsize\textsc{\color{muted}question}}\ \small (a) `Our interest income
was \underline{\hspace{1.6em}}' \ (b) `Other income (expense), net was
\underline{\hspace{1.6em}}'
\end{minipage}

\vspace{6pt}

%%% ---- the generated answer, token-shaded, legend beside it ------------
\begin{minipage}{\FIGonePANELWIDTH}
\small
\figoneanswer
\hfill
\raisebox{1.05\baselineskip}{%
  \begin{tabular}[t]{@{}l@{}}
    {\scriptsize\color{muted}probe score, across this answer's range}\\[2pt]
    {\scriptsize\color{muted}lower\,}\ramplegend{\scriptsize\color{muted}\,higher}
  \end{tabular}}
\end{minipage}

\caption{One generated answer to a two-part question about \FIGoneTICKER's
\FIGoneYEAR\ 10-K (item~\FIGoneITEM, a \FIGonePROMPTTOK-token prompt shown here
in excerpt). The supporting sentence for part~(b) was removed and replaced by a
passage of equal length from another filing; the original is struck through and
its \swapin{replacement} follows it. Scored tokens are shaded on a diverging
scale spanning this answer's score range, with the neutral step at its midpoint;
format and label tokens are not scored and are left unshaded. The scale is
within-answer, so shades are not comparable across items. The model
answers~(a) correctly at \FIGoneGOLDA\ and answers~(b) with \FIGoneSAIDB\
against a gold of \FIGoneGOLDB. This item separates its two parts perfectly
(\FIGoneAUC), as \FIGonePERFECT\ of the \FIGoneNITEMS\ items do, against a mean
of \FIGoneMEAN.}
\label{fig:hero}
\end{figure}

%% file: sections/02_related.tex
\section{Related work}
\label{sec:related}

Our relaxation stands in for the hallucination detection problem, whose
established solutions read the model's own uncertainty and supply our first
baseline. The line spans length-normalized entropy and
perplexity~\citep{malinin2021uncertainty}, semantic
entropy~\citep{farquhar2024semantic} and probes that recover it in one forward
pass~\citep{han2024sep}, sampling-based
agreement~\citep{manakul2023selfcheckgpt, chen2024inside},
attention-weighted variants~\citep{zhang2023focus}, and elicited
confidence~\citep{kadavath2022know}. None of them is defined over a single
token: the unit is a response or one of its sentences. A token-level comparison
therefore rests on a choice about aggregation; we state ours and report at both
units, per token and per part (\Secref{sec:uncertainty}).

A second line supplies our method rather than a bar to clear. Truthfulness
is linearly decodable: from a single forward pass a linear readout recovers
whether a statement is true~\citep{burns2023discovering,
marks2024geometry, li2024inference}. A small nonlinear readout does the same on
topics held out of its training~\citep{azaria2023internal}.
\citet{dubanowska2025ood} find that once
a dataset confound is controlled, more elaborate detectors fall back to the
level of a supervised linear probe, so the simplicity of the readout is not
a concession. Two cases matter for our design.
\citet{chwang2024androids} is the closest prior work to a streaming
token-level claim, and it reads the same thing we do: probes on internal
states at generated-token positions, predicting whether the generated content
is grounded in the context the model was given. Its label is the difference.
Three annotators mark the minimal spans that would have to change to make a
response grounded, reconciled to individual tokens by majority, so what the
probe is fit against is a judgment about the output.
\citet{obeso2025realtime} trains per
token and scores per entity by taking the maximum over the entity's tokens,
an aggregation that is neither response-level nor per-token. What this line
lacks is a construction in which the evidence is the only thing that moves:
a statement can be true whether or not its evidence was in the context.

A third line reads how the model uses its context rather than how confident
it is. The Lookback Lens trains a linear classifier on per-head ratios of
attention paid to the context against attention paid to the
generation~\citep{chuang2024lookback}. Two recent systems quantify context
use itself: \citet{yeh2026lumina} scores a token by how far the model's
predictions move when the retrieved documents are swapped for random ones,
and \citet{ridder2026ragognizer} attaches a detection head to an intermediate
hidden state and fine-tunes the model to report on itself. Our instrument
belongs to this line, and the Lookback Lens is our second baseline. Scored
per token on the same within-answer task, fit on the same answers and
transferred alike, the probe leads it by a margin whose interval excludes
zero (\Secref{sec:uncertainty}). Both recent systems also score per token, so
the unit is not what separates us from them: one needs a second forward pass
over substituted documents and the other needs the model retrained, where
ours reads a frozen model once, and both are scored against annotated
hallucination labels. \citet{sahoo2026confound} show that a linear probe
on hidden states can separate task format rather than the construct it was fit
for, and recommend reporting source-prediction accuracy alongside any probe
result, which we do (\Secref{sec:controls}).

%% file: sections/03_setup.tex
\section{Setup}
\label{sec:setup}

\input{figs/fig2_body}

We replace the question of whether a generated statement is true with the
question of whether the evidence for it was present in the context the model
was given. This changes the label's status rather than its difficulty. Truth
requires a fact about the world to check against; evidence presence is a
property of an input by construction, so it is known exactly for every token
with no annotation pass and no judge model. The price is scope, and
\Secref{sec:limitations} states what the narrower question leaves out. What we
get back is a corpus in which one thing varies and everything else is held
fixed, outlined in \Figref{fig:design} and specified below.

Items are two-part questions over real annual reports, each part asking for a
numeric value that appears verbatim in one sentence of the document, so a
part's evidence is a single identifiable sentence rather than a collection.
Throughout, a part is one half of a question as the model sees it, labeled (a)
or (b) by the order the two are rendered in; a span is the tokens generated in
answer to a part; and a sentence is what was removed from the document. A part
is not the same as a slot: each item fixes two slots, the sub-questions
themselves, before anything is rendered, and which of them is rendered first
alternates by item. The build discarded 5{,}225 candidate values to keep the
1{,}112 that make up 556 items across 65 issuers. A value had to carry at
least three digits, and no item pairs two equal values, since a model
answering one part would then answer the other correctly by accident.

For one part of each question the sentence carrying its value is replaced by a
donor from another filing, matched on character length rather than token
count. That yields 1{,}668 generations, three per item: one with both parts
supported, one with neither, and one with exactly one (\texttt{sup2},
\texttt{sup0} and \texttt{sup1}), each capped at 48 new tokens. Scoring
excludes format and label tokens, leaving a median of 9 scored tokens in
answers that run 13 to 47 generated tokens, so no answer reached the cap. Of
the 556 \texttt{sup1} answers, 536 retain at least one scored token, and
within-answer AUC needs both classes present among the kept tokens, so 493 are
scorable (Appendix~\ref{app:corpus}).

The model is
\texttt{nvidia/Minitron-4B-Base}~\citep{muralidharan2024minitron}, a
4.2B-parameter base model with 32 layers, a hidden width of 3{,}072 and a
4{,}096-token context window, so the corpus's 307 to 1{,}439-token prompts are
nowhere near truncation. We decode greedily and read the residual stream after
each block. Results are reported at layer 16, the first layer reaching 95\% of
the peak's excess over chance; the peak itself sits deeper
(\Secref{sec:geometry}). Appendix~\ref{app:depth} carries the depth curve.
Greedy decoding on this hardware is not bit-reproducible, so it also reports
how often a re-run changes the generated tokens and how far the headline moves
when it does.

The probe is an L2-penalized logistic regression at $C = 1.0$, fit under
five-fold cross-validation grouped by item so no item contributes to both a
fit and its own evaluation. A token's score is its signed distance to the
decision boundary. The five folds are formed over the fitting rows alone,
grouped by item, and balanced so that each fold holds an equal number of rows
rather than an equal number of items (Appendix~\ref{app:defs}). That precision
is not decoration: seven readings of five-fold grouping by item, each of them
defensible, span 0.0165 of AUC on identical data (Appendix~\ref{app:corpus}).
Inside one \texttt{sup1} answer we rank the kept tokens of the supported span
against those of the withheld span, giving an AUC computed within a single
answer, which we average across answers. There is one \texttt{sup1} answer per
item, so averaging across answers and resampling items are the same unit.
Intervals are bootstrapped over that unit rather than over rows, since tokens
inside an answer are not independent; 2{,}000 draws unless a figure states
otherwise.

%% file: figs/fig2_body.tex
%%% figs/fig2_body.tex -- Figure 2, the construction schematic.
%%% Macros and colors come from figstyle.tex (\input from main.tex's preamble).
%%% Nothing here is generated: the counts are typed, and each one carries its
%%% source file and key in the EDIT HERE block below.
%%%
%%% NOTE ON WIDTH: do not put \rule{\linewidth} inside the tabular. It forces
%%% the table to full text width, which left-packs every column and makes the
%%% figure look uncentered. The separator is \hline, which spans the table's
%%% natural width instead.
%%%
%%% ============================ EDIT HERE ============================
\def\FIGtwoTITLE{Two corpora: one to fit the probe, one to test it}
\def\FIGtwoFITANS{1{,}112}      % fit answers   = 556 sup2 + 556 sup0
\def\FIGtwoFITTOK{12{,}352}     % fit rows        results/z3_reconcile.json::CAUSE
\def\FIGtwoEVALANS{536}         % sup1 answers REACHING EVALUATION (>=1 kept row),
                                % computed from ground_capture_v3/items.jsonl. NOT 556:
                                % 556 sup1 answers are BUILT, 20 contribute no kept row,
                                % and the 6,269 tokens come from the remaining 536.
\def\FIGtwoEVALTOK{6{,}269}     % sup1 kept rows  headline_scores.json::n_tokens
\def\FIGtwoKEPT{3{,}195}        % semantic_a rows VAL/PREREG.md
\def\FIGtwoDELETED{3{,}074}     % semantic_b rows VAL/PREREG.md
\def\FIGtwoSCORED{493}          % scorable        probe_results.json::L16.primary.n_items
\def\FIGtwoEXCLIDS{55}          % excluded ids    manifest.json::format_token_ids_excluded
\def\FIGtwoMEDLEN{18}           % median generation  item4_length_discreteness
\def\FIGtwoMEDKEPT{10}          % median kept rows   VAL/fig1_numbers.json
\def\FIGtwoFOLDS{\texttt{GroupKFold(5)}}
%%% ===================================================================

\begin{figure}[t]
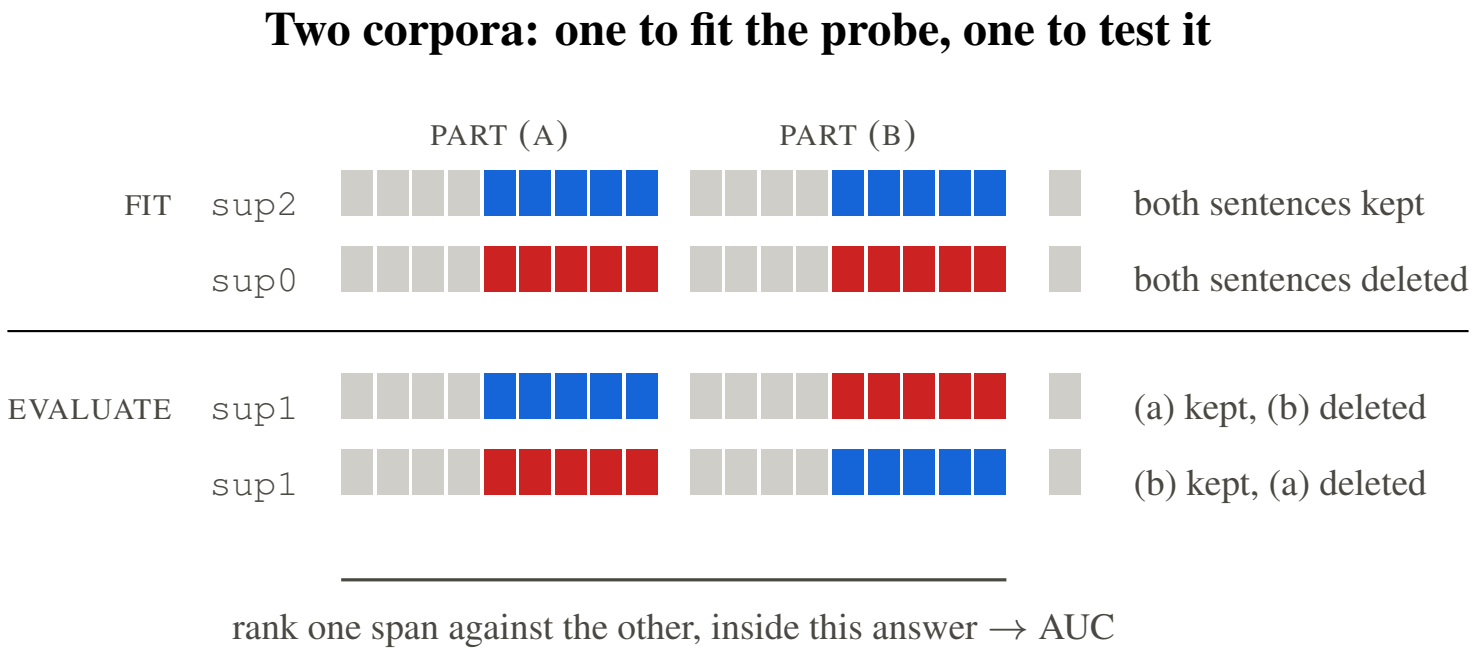

\centering
{\small\bfseries \FIGtwoTITLE}\\[6pt]

\setlength{\tabcolsep}{4pt}
\setlength{\arrayrulewidth}{0.4pt}
\renewcommand{\arraystretch}{1.3}

\begin{tabular}{@{}r@{\hspace{7pt}}l c@{\hspace{6pt}}c c@{\hspace{10pt}}l@{}}
 & & \spanw{\fhdr{part (a)}} & \spanw{\fhdr{part (b)}} & & \\[-1pt]
\fhdr{fit} & \fcnt{\texttt{sup2}} & \spanw{\cpart{condkeep}} & \spanw{\cpart{condkeep}}
  & \ctrail & \fcnt{both sentences kept} \\
 & \fcnt{\texttt{sup0}} & \spanw{\cpart{conddel}} & \spanw{\cpart{conddel}}
  & \ctrail & \fcnt{both sentences deleted} \\[3pt]
\hline
\\[-8pt]
\fhdr{evaluate} & \fcnt{\texttt{sup1}} & \spanw{\cpart{condkeep}} & \spanw{\cpart{conddel}}
  & \ctrail & \fcnt{(a) kept, (b) deleted} \\
 & \fcnt{\texttt{sup1}} & \spanw{\cpart{conddel}} & \spanw{\cpart{condkeep}}
  & \ctrail & \fcnt{(b) kept, (a) deleted} \\[2pt]
 & & \multicolumn{2}{l}{\color{figlab}\rule{\FIGtwoPAIRW}{0.6pt}} & & \\[-3.5pt]
 & & \multicolumn{2}{l}{\makebox[\FIGtwoPAIRW][c]{\fcnt{rank one span against
      the other, inside this answer $\rightarrow$ AUC}}} & & \\
\end{tabular}

\caption{All three conditions share the document and the two-part question;
only the supporting sentences change, and a deleted one is replaced by a donor matched to within one character
, so the document is always present in full. Color marks
whether a span's evidence survived, which \Figref{fig:hero} shades the probe's
estimate of. Grey cells are generated but not scored, \FIGtwoEXCLIDS\ token ids
in all: four label and currency tokens lead each part, and one closes the
answer and belongs to neither. Fitting where a whole answer is one class and
evaluating where one holds both is what makes the comparison within-answer: the
ranked spans share prompt, document, question and decoder pass, and part order
alternates exactly so position cannot predict which part kept its evidence.
Fit: \FIGtwoFITANS\ answers, \FIGtwoFITTOK\ tokens, \FIGtwoFOLDS\ by item.
Evaluate: \FIGtwoEVALANS\ answers, \FIGtwoEVALTOK\ tokens, \FIGtwoKEPT\ kept
against \FIGtwoDELETED\ deleted, \FIGtwoSCORED\ scorable. The cells are schematic.}
\label{fig:design}
\end{figure}

%% file: sections/04_results.tex
\section{Results}
\label{sec:results}

\input{figs/fig3_body}

Our headline result is that a linear readout at layer 16 separates supported
from withheld tokens inside a single answer at 0.862 AUC over 493 answers
(\Figref{fig:headline}). The rest of this section bounds it.
\Secref{sec:decodable} reports where in an answer the score falls,
\Secref{sec:controls} the nulls and positive controls,
\Secref{sec:uncertainty} the dissociation from correctness and confidence,
\Secref{sec:longdoc} what does and does not change at length, and
\Secref{sec:geometry} where in the network the signal sits.

%% file: figs/fig3_body.tex
\def\FIGthreeTITLE{The same token scores, pooled and ranked within answers}
\def\FIGthreePOOLED{0.765}      % matched pooled AUC, 493 answers
\def\FIGthreeWITHIN{0.862}      % headline_scores.json::auc
\def\FIGthreeCILO{0.841}        % headline_scores.json::ci[0]
\def\FIGthreeCIHI{0.882}        % headline_scores.json::ci[1]
\def\FIGthreeNITEMS{493}        % scorable, headline_scores.json::n_items
\def\FIGthreeNTOK{5{,}270}      % kept rows over those 493
\def\FIGthreeNPERCLASS{2{,}635} % per class, exact by construction
\def\FIGthreeBAR{0.70}          % probe_results.json::L16.primary.bar
\def\FIGthreeABOVEBAR{83}       % frac_items_above_bar, percent
\def\FIGthreeCLIPPED{263}       % count in the rightmost bin
\def\FIGthreeNATONE{253}        % items at AUC exactly 1.000
\def\FIGthreeWIDTH{\linewidth}
%%% ===================================================================

\begin{figure}[t]
\centering
{\small\bfseries \FIGthreeTITLE}\\[5pt]
\includegraphics[width=\FIGthreeWIDTH]{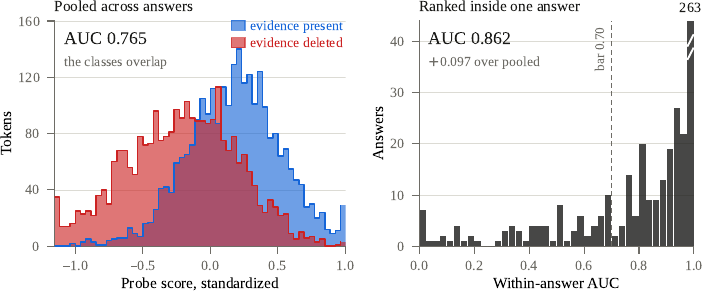}
\caption{Both panels describe the same \FIGthreeNITEMS\ answers, the ones
carrying both support classes among their scored tokens: \FIGthreeNTOK\ tokens,
\FIGthreeNPERCLASS\ with evidence present and \FIGthreeNPERCLASS\ with evidence
deleted. Left: every one of those tokens pooled across answers and ranked
together, AUC \FIGthreePOOLED; scores are drawn over the central 99\% with the
tails collected into the end bins. Right: the same scores ranked inside each
answer, one AUC per answer, AUC \FIGthreeWITHIN\ with a bootstrap interval over
answers of [\FIGthreeCILO, \FIGthreeCIHI], against the pre-declared bar of
\FIGthreeBAR\ that \FIGthreeABOVEBAR\% of answers clear. The rightmost bar is
clipped by the axis and holds \FIGthreeCLIPPED\ answers, \FIGthreeNATONE\ of
them at exactly 1.000.}
\label{fig:headline}
\end{figure}

%% file: sections/04a_decodable.tex
\subsection{The score localizes to the supported span}
\label{sec:decodable}

\Figref{fig:headline} gives the result and its interval. The probe's scores
are more comparable within an answer than across them: pooled across those
same answers rather than ranked inside each, they fall to 0.765.

The construction was built to ask where the score falls inside an answer.
Thresholding it recovers more of the supported span than next-token entropy
does, the entropy of the model's next-token distribution read at the
same position (Table~\ref{tab:localization}, \Figref{fig:hero}). Both spans
come from one generation, so the comparison is local rather than a difference
between answers.

\begin{table}[t]
\centering
\small
\renewcommand{\arraystretch}{1.1}
\begin{tabular}{@{}lcc@{}}
\toprule
 & probe & next-token entropy \\
\midrule
token IoU       & 0.545 & 0.461 \\
token precision & 0.772 & --- \\
token recall    & 0.696 & --- \\
\bottomrule
\end{tabular}
\caption{Recovery of the supported span. Token IoU: tokens both
selected and in the span, over tokens either selected or in the span. It is a
set overlap, not an AUC, so 0.5 is not a chance value
(Appendix~\ref{app:defs}). Token precision: of the tokens selected, the
fraction in the span. Token recall: of the tokens in the span, the fraction
selected. The threshold is set per fold so that the number of predicted tokens
matches the number of gold tokens on the training split, and is not tuned
(Appendix~\ref{app:validity}). IoU is paired over the 488 answers both
instruments score; precision and recall are the probe's alone, on 446 and 493
answers, precision being undefined on the 47 answers where the threshold
selected no tokens.}
\label{tab:localization}
\end{table}

Two caveats. Short answers give coarse scores, which is why so many land at
exactly 1.000; the median answer has only 9 scored tokens
(Appendix~\ref{app:corpus}). Longer answers score lower, by about 0.08 of AUC
per ten generated tokens. That belongs to the measure rather than to the
ceiling: restricting to answers with more scored tokens makes the slope
steeper rather than flatter, reaching 0.097 on the 118 answers with at least
six scored tokens per class, which a discreteness artifact would not do.

%% file: sections/04b_controls.tex
\subsection{Nothing else in the construction accounts for the result}
\label{sec:controls}

\input{figs/fig4_body}

\Figref{fig:controls} reports the battery: three pre-declared nulls and a
randomly initialized placebo that must sit at chance, two positive controls
that must sit high, and the result under two restrictions. The positive
controls are the point, since a set of checks that can only return all-clear
cannot fail. One of them is the answer-level gate, which asks of a whole answer
whether its document kept the supporting sentences or kept neither. A third
positive check sits outside the figure, since it is a paired score difference
rather than an AUC: restoring a withheld slot's evidence raises that slot's
score in the declared direction, with an interval excluding zero
(Appendix~\ref{app:validity}).

One pre-registered control failed. Which of an item's two slots a span answers
is decodable from the same activations, which we had declared should not be
the case. The separation runs below chance rather than above, which is equally
a failure: only its distance from 0.5 is informative here, not its direction.
It does not appear to carry the result: projecting out the direction that
encodes it moves the headline indistinguishably from a random direction of the
same norm, on a diagnostic with no pre-declared margin
(Appendix~\ref{app:validity}).

A related check comes from \citet{sahoo2026confound}, who show that probes on
hidden states can separate task format rather than the construct they were fit
for, and recommend reporting how well the source document can be predicted
from the same activations. Ours can be identified 2.8\% of the time against a
chance rate of 0.3\% across 296 documents. That cannot separate our two
classes, because both spans come from one generation and so from one document.
Appendix~\ref{app:validity} reports their staged protocol in full, and names
the arm of ours most exposed to it.
The battery answers the same concern from the other side: residualizing source,
length and position out of the activations moves the headline within its own
interval, and the two intervals overlap heavily.

%% file: figs/fig4_body.tex
\def\FIGfourTITLE{The instrument is checked in both directions}
\def\FIGfourBOW{0.781}          % gate bag-of-words baseline, an AUC.
                                % results/bow_answer_text.json, ground_capture_v3,
                                % seed 0, item-grouped, n=1,112, 0.7813 +/- 0.0228.
                                % An AUC because this float's axis is AUC and the
                                % gate row it is compared against is an AUC. The
                                % abstract keeps the percentage, where the number
                                % is a standalone claim compared to nothing.
                                % NOT the 72.9% this macro used to carry: that was
                                % an accuracy, and measured on results/ground_capture,
                                % the superseded v2 store.
\def\FIGfourNPLACEBO{151}       % placebo_randinit.json::n_items_scored
\def\FIGfourNPART{511}          % VAL/vf5_part_identity.json::n_items
\def\FIGfourNLENMATCH{257}      % b4 stage3 part_length_diff_le_0 n_items
\def\FIGfourNMAIN{493}          % probe_results.json::L16.primary.n_items
\def\FIGfourNGATE{1{,}112}      % bow_answer_text.json::n, gate contrast
\def\FIGfourWIDTH{\linewidth}
%%% ===================================================================

\begin{figure}[t]
\centering
{\small\bfseries \FIGfourTITLE}\\[5pt]
\includegraphics[width=\FIGfourWIDTH]{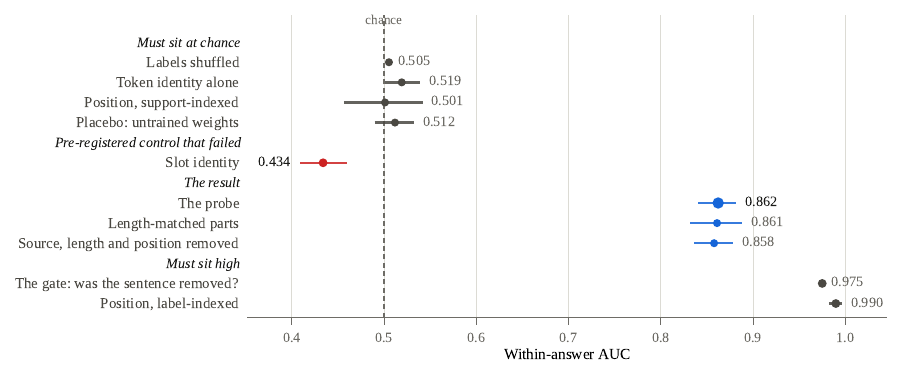}
\caption{Every control on the within-answer AUC axis, grouped by what passing
looks like. The two position rows are a pair: support-indexed asks a
position-only probe which part kept its evidence and must fail, label-indexed
asks which part is labeled (a) and must succeed, since position predicts the
label by construction. Slot identity is the support probe asked to separate an
item's two semantic slots on held-out \texttt{sup2} answers, where both slots
are supported, against a pre-declared target of 0.5. Length-matched parts
restricts the result to answers whose two parts hold the same number of scored
tokens; the row below it
residualizes source, length and position out of the activations. The gate is
answer-level rather than within-answer, over \FIGfourNGATE\ answers, against a
bag-of-words AUC of \FIGfourBOW\ on the answer text alone. Intervals are
item-level bootstraps over \FIGfourNMAIN\ answers except the placebo
(\FIGfourNPLACEBO), slot identity and label-indexed position (\FIGfourNPART),
and length-matched parts (\FIGfourNLENMATCH). Two rows carry no interval on
disk and are drawn as points.}
\label{fig:controls}
\end{figure}

%% file: sections/04c_uncertainty.tex
\subsection{The probe reads support, not correctness or confidence}
\label{sec:uncertainty}

\input{figs/fig5_body}

Answers that had their evidence and still got the value wrong are
indistinguishable, under the probe, from correctly answered supported ones:
their intervals overlap, and both sit far from the withheld class
(\Figref{fig:dissociation}). Entropy puts those same answers at its own
midpoint. A pre-registered test of that disagreement gives a difference in
placement of 0.272, interval [0.036, 0.552] (Appendix~\ref{app:defs}). It
rests on 70 spans, which bounds the claim (Appendix~\ref{app:validity}).

Comparing against entropy requires a choice about aggregation. Entropy is
defined over a response and the probe over a token, so neither can be compared
to the other until a scoring unit is fixed for both. Table~\ref{tab:units}
fixes it both ways. At either matched unit the probe leads with an interval
excluding zero. One unmatched comparison is worth naming: the probe per token
against entropy per part, whose interval includes zero. We report it because
it is the comparison a reader makes by default, since entropy is normally
reported per response, not because it is a result. The per-part unit is coarse
by construction, which is why its interval is the wider of the two rather than
the effect being weaker there.

Our second baseline admits the same comparison at one unit. The Lookback Lens,
scored per token on these same 488 answers and transferred as the probe is,
reaches 0.788, which the probe leads by a paired difference of $+$0.077 whose
interval excludes zero. Its per-part figure does not exist on this population
under the same protocol, so the table does not carry it.

\begin{table}[t]
\centering
\small
\renewcommand{\arraystretch}{1.1}
\begin{tabular}{@{}lcc@{}}
\toprule
 & scored per token & scored per part \\
\midrule
probe              & 0.865 & 0.904 \\
next-token entropy & 0.701 & 0.816 \\
\midrule
difference         & $+$0.164 & $+$0.088 \\
\bottomrule
\end{tabular}
\caption{Within-answer AUC for both instruments at both scoring units, on one
identical set of 488 answers (Appendix~\ref{app:corpus}). Scored per token
ranks individual generated tokens; scored per part averages each span's kept
rows first, then ranks the two spans, so a per-part AUC takes one of three
values
per answer and its mean is the fraction of answers whose supported span
outranks its withheld one. Both differences have intervals excluding zero.
Comparing across the diagonal instead, a per-token probe against per-part
entropy, mismatches the units and gives $+$0.023 with an interval that
includes zero.}
\label{tab:units}
\end{table}

%% file: figs/fig5_body.tex
%%% figs/fig5_body.tex -- Figure 5, the dissociation.
%%% Artwork: figs/fig5_dissociation.pdf, built by mkfig5.py. Every value read
%%% from results/entropy_dissociation.json on 2026-09-24.
%%%
%%% WORDING CONSTRAINT. That file's R4_WORDING_BINDING pre-commits the claim
%%% this figure supports. NEVER write "beyond the endpoint", "past
%%% supported_correct", or anything implying the supported-but-wrong class sits
%%% OUTSIDE the supported end: f_probe is 0.8374 with an interval [0.6601,
%%% 1.0223] that includes 1. The permitted claim is INDISTINGUISHABILITY, shown
%%% by the overlap of the two supported intervals. n = 70 bounds all of it.
%%%
%%% ============================ EDIT HERE ============================
\def\FIGfiveTITLE{The probe and entropy disagree about the answers that mattered}
\def\FIGfiveNWITHHELD{492}      % STEP1_dissociation.n_paired_records.withheld
\def\FIGfiveNCORRECT{423}       % .supported_correct
\def\FIGfiveNWRONG{70}          % .supported_wrong
\def\FIGfiveDRAWS{10{,}000}     % bootstrap.draws
\def\FIGfiveWIDTH{\linewidth}
%%% ===================================================================

\begin{figure}[t]
\centering
{\small\bfseries \FIGfiveTITLE}\\[5pt]
\includegraphics[width=\FIGfiveWIDTH]{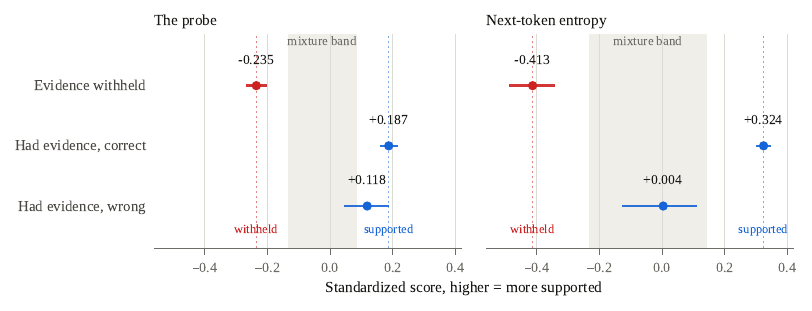}
\caption{Mean score per span for three classes of answer under each
instrument, with \FIGfiveDRAWS-draw bootstrap intervals over spans. Evidence
withheld: the span whose supporting sentence was replaced. Had evidence,
correct: the span whose sentence survived and whose value the model got right.
Had evidence, wrong: the span whose sentence survived and whose value the model
got wrong. The mixture band is the middle half of the gap between each
instrument's own two endpoint classes. Entropy is sign-flipped so that higher
means more supported in both panels, and the panels share an $x$ axis. The three
classes hold \FIGfiveNWITHHELD, \FIGfiveNCORRECT\ and \FIGfiveNWRONG\ spans.}
\label{fig:dissociation}
\end{figure}

%% file: sections/04d_longdoc.tex
\subsection{Document length moves the model, not the signal}
\label{sec:longdoc}

\input{figs/fig6_body}

Our primary corpus tops out at 1{,}439 prompt tokens, so length is tested on a
separate padded corpus (\Figref{fig:length}), where filler is added to the
document and the prompt grows with it. Its label is item-level, evidence
present against substituted (Appendix~\ref{app:defs}), so its AUCs are not
comparable to the within-answer headline. We pre-registered that the signal
should appear deeper as the document grows: a probe reading whether a
supporting sentence exists anywhere cannot settle that until the document has
been integrated. It is refuted. Across an eleven-fold change in document
length the depth at which the signal appears does not move on the four layers
probed there, and its strength stays flat within interval at every length.

The model's behavior does move. Answers that decline to give a value fall from
57.3\% to 9.3\% as the document grows, while the supported control stays low
throughout (Appendix~\ref{app:validity}). A detector that runs during
generation is most useful where the model has stopped hedging on its own.

%% file: figs/fig6_body.tex
\def\FIGsixTITLE{Context length moves the model, not the signal}
\def\FIGsixN{150}               % n_common_uids, paired across all four lengths
\def\FIGsixDRAWS{2{,}000}       % depth_vs_length.json::bootstrap.draws
\def\FIGsixSHORT{300}           % median unpadded DOCUMENT length, in tokens
\def\FIGsixLONG{3{,}200}        % longest padded length (the floor; median 3,242)
\def\FIGsixLAYER{16}            % argmax and crossing layer at every length
\def\FIGsixWIDTH{\linewidth}
%%% ===================================================================

\begin{figure}[t]
\centering
{\small\bfseries \FIGsixTITLE}\\[5pt]
\includegraphics[width=\FIGsixWIDTH]{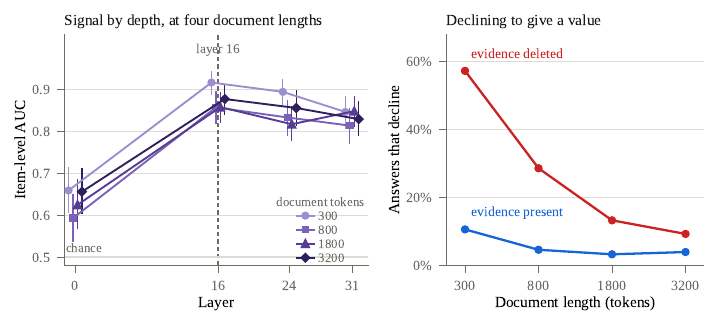}
\caption{Both panels use a padded corpus, \FIGsixN\ items paired across all
four lengths, with \FIGsixSHORT\ tokens being the median unpadded document.
Left: the probe's AUC by layer at each document length, with
\FIGsixDRAWS-draw bootstrap intervals paired across lengths. The label here is
item-level, evidence present against substituted, rather than the
within-answer label used elsewhere in this paper, so these values are not
comparable to the headline. Argmax and the first layer reaching 95\% of the
peak's excess over chance are both layer \FIGsixLAYER\ at every length, with
intervals of [\FIGsixLAYER, \FIGsixLAYER] at \FIGsixSHORT\ and at
\FIGsixLONG\ tokens. Only four layers were probed here, so each argmax is
resolved to the nearest probed layer; the denser sweep of
\Secref{sec:geometry} puts the peak at layer 24. Right: the share of answers
containing a phrase declining to give a value, on the same items, \FIGsixN\
per point, plotted separately for answers whose evidence was deleted and for
the supported control.}
\label{fig:length}
\end{figure}

%% file: sections/04e_geometry.tex
\subsection{The signal is mid-network}
\label{sec:geometry}

Depth is swept over 17 layers on a second, independently collected set of
activations over the same items, with the within-answer label rather than the
item-level one of \Secref{sec:longdoc}. Decodability rises into the middle of
the network and falls before the output. The layer of highest AUC is 24, but
its bootstrap interval spans nine layers, so the peak is not resolvable; the
first layer reaching 95\% of the peak's excess over chance is 16, with an
interval of [16, 20], and that is the statistic we report. It lands on 16 under
either of the two ways that crossing can be computed, and it is selected on
this second collection rather than on the answers the headline is measured
over. The curve, both computations, and where in activation space the signal
sits are in Appendix~\ref{app:depth}, which also sets our crossing against the
closest prior report on depth.

%% file: sections/05_limitations.tex
\section{Limitations}
\label{sec:limitations}

The largest limitation is one we tested for and failed. We pre-registered the
question of whether the score depends only on the evidence for the span being
scored, and both arms failed. Holding a span's own evidence present and adding
the other part's raises that span's score, at 0.938 within-answer AUC against
a declared target of 0.5; holding its own evidence absent and adding the other
part's raises it as well, at 0.899. The score therefore carries an offset from
the global evidence state of the prompt, so a single threshold will not
transfer across prompts of differing evidence density. That rules out a
calibrated absolute score and leaves the within-answer ranking as the claim.
One caveat bounds the size of the failure without changing its direction: both
arms compare conditions, so the generated text differs between them and the
effect conflates the other part's evidence state with different generated
content. The full record, including a statistic we specified badly and
retracted, is in Appendix~\ref{app:validity}.

We have one corpus, so we cannot run the train-on-one-evaluate-on-another test
that this class of detector is reported to
fail~\citep{dubanowska2025ood}. A second model family reaches 0.852 on the
same construction, with an interval overlapping the headline's, but that is a
replication and not a transfer test. Both models are small, and we place no
depth fraction on the second, which was not probed densely enough to support
one (Appendix~\ref{app:depth}).

The corpus is narrow in a way that bounds every result measured on it. Every
gold answer is an integer of at least three digits with no decimal point,
drawn from a 10-K filing dated 2014 to 2024 (Appendix~\ref{app:corpus}). Our
provenance does not record the model's training cutoff, so we cannot rule out
that an answer we deleted from the context remains available from the weights.
The headline is also measured only on the answers the within-answer statistic
can score, and pooled over the ones it cannot the same score sits close to
chance (Appendix~\ref{app:corpus}).

Two defects in the corpus builder are named here and not fixed. The
substitution always targets the same slot of the two, though which part of the
question carries it is randomized. That slot's gold values are slightly shorter
and smaller on several measures, so the two classes are not exchangeable by
construction (Appendix~\ref{app:corpus}). Matching the two slots on length and
magnitude, and alternating which of them is deleted, would fix both.

Two further limitations fall on the readout rather than the corpus. The fitted
direction is sufficient but not unique (Appendix~\ref{app:depth}). And one of
the nulls does not reproduce: a check on whether the probe reads which position
carried the supported slot gives different values under its stored protocol and
under a later reconstruction of it, so that confound is recorded as unexcluded
(Appendix~\ref{app:validity}).

%% file: sections/06_conclusions.tex
\section{Conclusion}
\label{sec:conclusion}

Replacing an annotated hallucination label with a relaxation we construct
makes the question measurable. Because we delete the supporting sentence
ourselves, the label is a property of the input rather than a judgment about
the output, and both classes can be placed inside a single generated answer.
On that construction, evidential support is linearly decodable per token, and
at matched units it is distinct from output uncertainty rather than a
restatement of it. The per-token score also localizes, which a single score
for a whole response cannot do. What the construction needs is only that the
support for a claim arrive as a unit we can withhold, which a retrieved passage
or a tool's return also does.

What we do not have is calibration: the score ranks spans within one answer and
carries an offset from the evidence state of the whole prompt, so the open
problem is not whether support is readable but whether it can be read on an
absolute scale. That bound is a control we pre-registered and failed, not a
caveat we added afterward, and four further findings of our own were withdrawn
on the same record (Appendix~\ref{app:validity}).

%% file: sections/90_ai_statement.tex
\section*{Statement on the use of generative AI}

Generative AI tools were used substantially in this work, and this statement is
specific about where, because a brief description would understate it. The
division of labor throughout was that the authors set the design and made the
decisions, and AI tools carried out much of the implementation and checking
under that direction.

\textbf{Research design and pre-registration.} The relaxation this paper
substitutes for hallucination detection, the two-part construction that makes
it decidable, the pre-registered implications VF1 through VF5, and the
threshold of $0.70$ fixed before data collection were specified by the authors.
LLM-based assistants were used to iterate on their wording and to argue against
them before they were registered. The decisions that determine what this paper
measures are the authors'.

\textbf{Implementation.} Most of the code was written with assistance from an
LLM-based coding agent operating on the repository: the corpus builder, the
activation capture, the probe, and the analysis scripts. Every load-bearing
path was then checked by the authors, by reading it and against unit tests the
authors wrote. The construction's label does not depend on a model's judgment
at any point. A supporting sentence is deleted and replaced by a real sentence
taken from another filing, so the label is a property of the input; no part of
the corpus text is model-generated, and no annotation model was used. The role
of AI here was to implement a specification, not to produce or to label data.

\textbf{Analysis and verification.} Much of the numerical verification reported
in Appendices~\ref{app:validity} and~\ref{app:corpus} was carried out with AI
assistance, including the reconciliation of the pooled and within-answer
figures over one population, the enumeration of the seven fold partitions and
their spread, the counts behind the $n$ chain, and the audit that found the
mismatched row sets behind Table~\ref{tab:units}. Several corrections the paper
now reports as its own were produced that way. The authors independently
verified the corpus's reported properties with their own exploratory analysis.

\textbf{Writing, figures and literature.} Drafting and editing were iterative
between the authors and LLM-based assistants across every section, and the
authors edited the whole paper by hand. Figures were designed with AI
assistance and their \LaTeX{} produced the same way. AI assistance was used for
literature analysis, including checking this paper's characterizations of cited
work against the sources, which produced two corrections to
\Secref{sec:related}. The bibliography was compiled and checked by the authors
against each publisher's record.

\textbf{What generative AI was not used for.} No synthetic data was generated
for any purpose. No theoretical model, mathematical claim, or proof was
developed with AI assistance; the paper makes none beyond the definitions in
Appendix~\ref{app:defs}. No translation was involved.

\textbf{Responsibility.} The authors are responsible for the contents of this
submission. Because AI tools were used in the analysis, the points at which a
fabricated number or a confidently wrong claim would have been load-bearing
were treated as the ones to verify by hand, and each was checked against the
stored artifacts. The pre-registration record, the retractions, and the
reconciliations in Appendix~\ref{app:validity} and
Appendix~\ref{app:corpus} are the audit trail for that checking rather than a
separate exercise.

%% file: sections/91_reproducibility.tex
\section*{Reproducibility statement}

We do not release code, activations, or the corpus. The corpus is built from
public annual reports by way of a third-party curated collection that we do not
name here, because naming it would compromise anonymity; we will name it in the
camera-ready. The activations are internal states of a released base model and
we are not distributing them. What we do claim is that the experiment can be
rebuilt from this document: \Secref{sec:setup} specifies the corpus, the model,
the layer, the probe and the fitting discipline; Appendix~\ref{app:defs} gives
every statistic in closed form, including the ones that are easy to compute a
different way; Appendix~\ref{app:corpus} gives the construction, the filter
chain from answers built to answers scored, the two builder defects we did not
fix, and the exclusions and their direction of bias; and
Appendix~\ref{app:depth} identifies which collection each depth and geometry
result comes from, since they are not all the same collection.

Two things in Appendix~\ref{app:corpus} are addressed to a reimplementer rather
than to a reader. The Reproduction subsection reports what a specification has
to say to be reproducible: seven readings of ``five-fold cross-validation
grouped by item,'' each of them defensible, span $0.0165$ of AUC on
byte-identical data, which is wider than several differences this paper treats
as meaningful elsewhere, so the fold partition is stated exactly rather than by
name. The same subsection separates two pooled AUCs that are computed over
different populations, and names a stored field whose obvious reading returns a
plausible number for the wrong quantity. Appendix~\ref{app:validity} carries
the pre-registration record, the three implications that failed, the statistic
we retired, and the four findings we withdrew under our own checks, which is
the material a replication would otherwise have to rediscover. One provenance
gap is stated where it belongs and repeated here: no manifest in this project
records the library version that produced the original run, though the
published value reproduces under the versions named in
Appendix~\ref{app:corpus}.

%% file: sections/A_definitions.tex
\section{Definitions}
\label{app:defs}

\begin{description}\setlength{\itemsep}{2pt}

\item[Within-answer AUC.] For one answer holding $n_+$ supported and $n_-$
withheld scored tokens, $(R_+ - n_+(n_++1)/2)\,/\,(n_+ n_-)$, where $R_+$ sums
the ranks of the supported tokens when that answer's $n_+ + n_-$ scored tokens
are ranked in ascending order of score. The ranks are argsort ranks rather than
average ranks, and ties do not arise for continuous probe scores. The primary
statistic is the mean of this over answers; an answer with $n_+ = 0$ or
$n_- = 0$ has no value and is excluded (Appendix~\ref{app:corpus}).

\item[Pooled AUC.] The same expression evaluated once over the scored tokens of
all answers together, so a token is ranked against tokens from other answers.
Differences in an answer's overall score level, which the within-answer form
removes by construction, count against it.

\item[Item-level AUC.] The item's generated rows are mean-pooled into one
activation vector; the classifier is fit and scored on those vectors, and the
scores are ranked across items against a label of whether the item's document
retained the supporting evidence or had it substituted. Used only for the
padded-corpus sweep of \Secref{sec:longdoc}. Its direction is fit on pooled
activations rather than on rows, so it is neither the probe below nor a pooling
of that probe's scores, and its values are not comparable to the within-answer
primary.

\item[The probe.] L2-penalized logistic regression, $C = 1.0$, lbfgs solver
(scikit-learn's default, not set explicitly), at most $2{,}000$ iterations, fit
on the kept rows of \texttt{sup0} and \texttt{sup2} answers and evaluated on
the kept rows of \texttt{sup1} answers at layer $16$. The five folds are formed
over the fitting rows alone, grouped by item, and balanced so that each fold
holds an equal number of rows rather than an equal number of items.

\item[The answer-level gate.] The same probe family asked whether a whole
answer came from a document that retained its supporting sentences or from one
that retained neither, fit on \texttt{sup2} against \texttt{sup0} rows and
evaluated out of fold on those same rows. Both an AUC and an accuracy at a
decision boundary of zero exist for it; \Figref{fig:controls} carries the AUC,
matching that figure's axis. It is benchmarked against a bag-of-words
classifier on the answer text rather than against chance
(Appendix~\ref{app:corpus}).

\item[Next-token entropy.] The entropy of the model's next-token distribution,
$-\sum_v p_v \log p_v$ in nats, evaluated at the position whose activation the
probe reads for that token. It is negated before use, so that higher means more
supported and its orientation matches the probe's.

\item[Per-token and per-part scoring.] Scored per token, each kept row is one
ranked unit. Scored per part, a part's kept rows are averaged first and the part
is one ranked unit, so an answer contributes two units rather than one per
token. A per-part within-answer AUC therefore has $n_+ = n_- = 1$ and takes a
value in $\{0, 0.5, 1\}$, so its mean over answers is the fraction whose
supported part outranks its withheld one.

\item[Token IoU.] Within one answer, $|S \cap G| \,/\, |S \cup G|$ for $S$ the
token set the threshold selects and $G$ the supported span. It is a set overlap
and not an AUC, so $0.5$ is not a chance value for it, and there is no clean
chance value: the reference depends on the sizes of both sets.

\item[Token precision and recall.] With $S$ and $G$ as above, precision is
$|S \cap G| \,/\, |S|$ and recall $|S \cap G| \,/\, |G|$, each taken within one
answer and then averaged. Precision has no value when the threshold selects
nothing, so its mean runs over fewer answers than recall's, whose denominator
is at least $1$ for every scorable answer by construction.

\item[The $f$ placement statistic.] Anchored on the mean of the withheld class
$\bar{w}$ and the mean of the supported-and-correct class $\bar{c}$,
$f(x) = (\bar{x} - \bar{w})\,/\,(\bar{c} - \bar{w})$, so $f = 1$ places a class
at the supported-and-correct endpoint of its own instrument's range. A
difference in placement compares $f$ for one class under two instruments. For
the supported-but-wrong class the interval on $f$ includes $1$, which is why
the claim is indistinguishability rather than placement.

\item[The $g$ statistic, retired.] $g(X) = (\bar{X} -
\overline{\texttt{sup0}})\,/\,(\overline{\texttt{sup2}} -
\overline{\texttt{sup0}})$: the same form as $f$, but anchored on two different
conditions rather than on two classes of span inside one generation. Its
denominator therefore mixes the effect of the evidence with a difference in
generated text, which $f$'s does not, and within-answer AUC replaced it
(Appendix~\ref{app:validity}).

\item[The bootstrap.] Intervals resample the answer, never the row, because
tokens inside one answer are not independent; the interval is the $2.5$ and
$97.5$ percentiles of the resampled means. Draw counts differ by experiment and
are given at each use.

\item[Depth fraction.] The layer index divided by the model's layer count, $32$
here. It is the axis for any comparison across models or against another report,
since a layer index alone is not comparable between networks of different depth.

\item[Ninety-five percent of peak excess over chance.] The first probed layer at
which $\mathrm{AUC} - 0.5 \ge 0.95\,(\mathrm{peak} - 0.5)$. The excess over
chance is taken rather than the raw AUC because an AUC's floor is $0.5$ and not
$0$, so a fixed fraction of the raw value would cross far too early.

\item[Squared projection onto the top-$k$ principal subspace.] For a unit
direction $u$ and the matrix $P_k$ of the top $k$ principal components,
$\lVert P_k^{\top} u \rVert^2$. A uniformly random unit direction in $d$
dimensions has expectation exactly $k/d$, which is analytic rather than
estimated.

\end{description}

%% file: sections/B_validity.tex
\section{Validity: the pre-registered record and the findings we withdrew}
\label{app:validity}

\subsection{The pre-registered items}

Five implications were declared before any of them was run, and a sixth was
declared after the first of them failed. Table~\ref{tab:prereg} reports all
six: the three that failed, the two never run, and the one that passed. The
labels VF1 to VF5 are the pre-registration's own, kept here so that each row
can be checked against the registered document rather than against our
description of it.

\begin{table}[h]
\centering
\small
\renewcommand{\arraystretch}{1.15}
\begin{tabular}{@{}lp{4.9cm}p{5.0cm}@{}}
\toprule
item & declared in advance & outcome \\
\midrule
VF5 & Part identity is not decodable. Target $0.5$; pass only if the interval
contains $0.5$ and its upper bound does not exceed $0.60$. &
\textbf{FAIL.} $0.434$, interval $[0.409, 0.460]$, $n = 511$. Below chance, and
the interval does not contain the target. \\
VF1 & Dose response and locality, measured by $g$. Equivalence, margin $15\%$ of
the anchor gap; pass only if the whole interval falls inside the band. &
\textbf{FAIL} on both probe arms. Entropy passes one arm and fails the other. \\
VF2 & Restoration. Positive direction, no margin; the interval must exclude
zero. &
\textbf{PASS.} Mean paired difference $+12.64$, interval $[12.13, 13.17]$,
$n = 506$. \\
VF3 & Irrelevant evidence present: $g$ inside $[-0.15, 0.15]$ on a condition
that adds an unrelated sentence to \texttt{sup0}. A rise would be a serious
finding against us. &
\textbf{NOT RUN.} Needs a corpus and activations that do not exist. Declared
build-only. \\
VF4 & Evidence position within the chunk: $|g(\text{early}) - g(\text{late})|
< 0.15$. Presence, not salience. &
\textbf{NOT RUN.} Same reason. \\
VF1b & Locality without a ratio. Target $0.5$ on both arms, band
$[0.40, 0.60]$; pass only if the whole interval sits inside the band. &
\textbf{FAIL} on both arms. \\
\bottomrule
\end{tabular}
\caption{The six pre-registered validity implications and their outcomes. VF1b
was declared after VF1 failed, which the pre-registration states in its own
words rather than leaving to be inferred. VF3 and VF4 are stated in terms of
$g$, which was retired before either could be run.}
\label{tab:prereg}
\end{table}

\subsection{The placebo was not pre-declared}

The abstract, the introduction, \Secref{sec:controls} and \Figref{fig:controls}
all separate three pre-declared nulls from a randomly initialized placebo, and
the separation is deliberate. The pre-registration declares three nulls and one
positive control. The placebo was added afterward, because a comparison paper
reported one. It is a null in the sense that it must sit at chance, and it is
not part of the pre-registered record.

\subsection{Slots and rendered labels}

Two things in this construction are easy to conflate, and three of the items
below turn on the difference. Each item fixes two semantic slots before
anything is rendered. The substitution under \texttt{sup1} always removes the
sentence supporting the second slot, so in every \texttt{sup1} item that slot
is the withheld one and the other is the supported one: on \texttt{sup1}, slot
identity and support status are one partition, not two. Which slot is rendered
first, and so which one the model sees labeled (a), alternates by item. The
rendered label therefore follows position and the slot does not, and the two
disagree for half the corpus. \Figref{fig:design} shows the alternation, and
its kept and deleted counts are the slot split, which on \texttt{sup1} is the
same thing as the support split.

This is why VF5 is posed on \texttt{sup2}: there both slots are supported, so
slot identity is the only thing left for a probe to separate. It is also why
the two position rows of \Figref{fig:controls} are a separate pair rather than
the same check under another name. VF5 asks about the slot; they ask about the
rendered position.

\subsection{Dose response and locality (VF1)}

Against declared bands of $[-0.15, 0.15]$ for the span whose evidence was
removed and $[0.85, 1.15]$ for the span whose evidence survived, the probe at
layer 16 gives $0.376$, interval $[0.342, 0.408]$, and $0.669$, interval
$[0.631, 0.716]$. Both intervals fall outside their bands, so both arms fail.
Entropy gives $0.279$, interval $[0.210, 0.345]$, which fails, and $0.903$,
interval $[0.872, 0.930]$, which passes. The ordering is monotone and was
reported, but the pre-registration states that ordering is not the claim.

A sensitivity check was declared on the subset of items whose answer is
byte-identical across all three conditions, with the rule that a subset below
$30$ items be marked underpowered rather than reported as a number. Two items
qualify. It is marked underpowered and no number is given.

\subsection{Locality without a ratio (VF1b), declared after VF1 failed}

VF1b asks VF1's question with no ratio in it: the same span, the same local
evidence state, and only the other part's evidence differing. Arm 1 compares the
supported slot's spans under \texttt{sup1} against the same slot's spans under
\texttt{sup2}, so the span's own evidence is present in both. Arm 2 compares the
withheld slot's spans under \texttt{sup1} against \texttt{sup0}, so the span's
own evidence is absent in both. A score depending only on local evidence gives
$0.5$ on both.

Arm 1 gives $0.938$, interval $[0.927, 0.947]$, $n = 508$. Arm 2 gives $0.899$,
interval $[0.885, 0.913]$, $n = 503$. Both intervals lie far above the declared
band, so both arms fail. Arm 1 was declared as likely to fail before it was run,
on the stated grounds that the size and direction of the miss was the quantity
wanted.

One caveat bounds the size of this failure without changing its direction, and
it is large. Both arms compare two conditions, and the model regenerates its
answer under each condition, so the text being scored is not the same text. The
effect therefore conflates the other part's evidence state with a difference in
generated content, and this design cannot separate them. Separating them needs a
contrast that varies the other part's evidence inside a single generation, which
this corpus does not contain.

\subsection{Restoration and slot identity (VF2 and VF5)}

VF2 asks whether restoring a span's evidence raises its score. Scoring the
withheld slot's spans under \texttt{sup1} against the same slot's spans under
\texttt{sup2}, paired by item, the mean difference is $+12.64$ in probe units,
interval $[12.13, 13.17]$, over $506$ items. The interval excludes zero in the
declared direction, so it passes. It is paired at the item level only: the model
regenerates, so tokens are not matched across the two conditions.

VF5 asks whether the support probe, without refitting, separates the two slots
on held-out \texttt{sup2} answers, where both are supported. It gives $0.434$,
interval $[0.409, 0.460]$, over $511$ answers against a target of $0.5$. The
interval does not contain the target and sits below chance, so the control
fails; only its distance from $0.5$ is informative, not its direction. Nothing
was dropped from any other result because of it: the headline is computed over
the population it would have been computed over had the control passed. In the
artifacts this is the contrast between \texttt{semantic\_a} and
\texttt{semantic\_b}, which are the slots and not the rendered labels.

\subsection{The four-stage confound check}

\citet{sahoo2026confound} give a staged protocol for establishing that a probe
reads its construct rather than the task's format. We ran it at layer 16 against
the primary, $0.862$ with an interval of $[0.841, 0.882]$ over $493$ answers.

Stage 1 asks whether the source document is identifiable from the activations.
It is, at $2.8\%$ against a chance rate of $0.3\%$ over $296$ sources, and the
source is constant within every evaluation comparison, in every item, because
both spans come from one generation.

Stage 2 asks about answer options. We free-generate, so there are none and the
stage has no analogue here. Two substitute scalars are reported instead:
rendered position separates at $0.5010$, interval $[0.456, 0.542]$, and an
answer's own generated length takes one value per item, so ranking on it inside
an answer gives exactly $0.5$. That is not the length Stage 3 controls, which is
the count of scored tokens in each of the two parts and differs between them in
most answers.

Stage 3 asks for the result under format control. Restricting to answers whose
two parts hold the same number of scored tokens gives $0.8609$, interval
$[0.832, 0.888]$, over $257$ answers; within one token, $0.8748$ over $353$;
within two, $0.8738$ over $437$.

That restriction does two things at once and cannot separate them. Inside a
\texttt{sup1} answer one rendered part keeps its evidence and the other loses
it, so the two parts are the two classes; matching their scored-token counts is
therefore also a restriction to the answers whose rank grid is balanced, which is
where the statistic is least coarse (Appendix~\ref{app:corpus}). Landing at
$0.8609$ against $0.8621$ unrestricted is consistent with both readings and
distinguishes neither.

Stage 4 asks for the result with the named confounds residualized out. Removing
source, length and position gives $0.8577$, interval $[0.836, 0.879]$, over
$493$ answers, with $2.4\%$ of the variance removed; removing format alone gives
$0.8627$, interval $[0.841, 0.882]$, with $0.5\%$ removed.

The artifact's own summary reads that the check passes all four stages. That is
three passes and one substitution, and we report it as such.

\subsection{Where this construction is most exposed}

The same check names the arm most open to the critique, and it is not the
primary. It is the gate. The gate classifies \texttt{sup2} against
\texttt{sup0} at the answer level, where the two conditions have wholly
different documents and nothing is held constant inside a comparison. That is
the regime in which the critique bites: with nothing held constant, a high
separation is not evidence that a probe reads support rather than format. So the
gate is a sanity check on the instrument and not a support result, and
\Secref{sec:controls} uses it as one, as a positive control that must come out
high and is benchmarked against a classifier on the answer text rather than
against chance. The within-answer primary is the arm the construction exists to
protect, and the critique does not reach it, because both of its classes come
from a single generation.

\subsection{A statistic we specified badly and retracted}

$g$ (Appendix~\ref{app:defs}) anchors on two different conditions, so its
denominator is a difference between activations from two different generations.
Part of that denominator is a difference in generated text rather than a
difference in evidence, and the ratio inherits the confound. The
pre-registration records the confound of the anchors before VF1 was run and the
retirement after it.

$g$ is retired and VF1 is not relabeled: its failure stands as declared against
the band declared for it. VF1b replaces the question with a measurement that has
no ratio, and within-answer AUC is used everywhere else. We report the
retraction rather than substituting a better-behaved statistic and presenting
the result as though that statistic had been declared in advance.

\subsection{Findings we withdrew}

Each row is a claim we made, the check that caught it, and what stands now.

\begin{table}[h]
\centering
\small
\renewcommand{\arraystretch}{1.15}
\begin{tabular}{@{}p{3.1cm}p{7.6cm}p{2.9cm}@{}}
\toprule
what we claimed & what the check found & status \\
\midrule
The signal lives in the directions carrying most of the activation variance. &
A principal component sweep at layers 16 and 24. The top component at layer 16
carries $47.5\%$ of the variance and scores AUC $0.457$, interval
$[0.431, 0.483]$: below chance, with the interval excluding $0.5$. The $16$
components spanning $90\%$ of the variance retain $36\%$ of the probe's margin,
so $64\%$ lies outside them; at layer 24 the four components spanning $90\%$
retain $13\%$. That $64\%$ is measured against this sweep's $16$-component grid
point; the exact crossing is $11$ components, which is the figure
Appendix~\ref{app:depth} quotes. &
Withdrawn, and reversed. Appendix~\ref{app:depth} states the opposite. \\
Span recovery at token IoU $0.677$. &
A threshold rule committed to in advance. The earlier rule tuned its threshold
per fold to maximize IoU, scored against the largest gold span only, and
discarded extra predicted spans. Under the committed rule token IoU is $0.545$,
interval $[0.518, 0.573]$; the share of answers above $0.5$ falls from $86.8\%$
to $65.9\%$; and the earlier operating point over-selects by $1.58\times$, which
an F1 of $0.751$ had concealed. &
Withdrawn. \Secref{sec:decodable} reports the committed value. \\
A baseline matches or beats the probe, at $+0.011$, also quoted as $+0.023$. &
A twelve-cell matrix crossing instrument against scoring unit. Both figures pair
a per-token probe against a per-part entropy, and they are the only two cells of
the twelve whose interval includes zero. At a matched unit the difference is
$+0.164$, interval $[0.143, 0.184]$, per token, and $+0.088$, interval
$[0.051, 0.125]$, per part. &
The claim is withdrawn. The number $+0.023$ still appears in
\Secref{sec:uncertainty}, named there as the mismatched cross-unit cell whose
interval includes zero, which is the opposite of the claim withdrawn here. \\
The within-answer information bound and the AUC independently select layer 24. &
Withdrawn on a bad basis, then re-established weakly. The sequence is below. &
Stated weakly. \\
\bottomrule
\end{tabular}
\caption{Findings withdrawn by our own checks.}
\label{tab:withdrawn}
\end{table}

The fourth row is a sequence rather than one check. The claim was withdrawn on
the grounds that the two curves peak at different layers. That was not a
comparison: the information curve used was the one for the gate, which asks
whether a whole answer came from a document that kept its supporting sentences,
while the AUC curve was the within-answer one. They measure different problems,
and the gate is close to saturated (\Figref{fig:controls}). The withdrawal was
itself retracted the same day and the comparison that was owed was run on one
task. On the within-answer task both point estimates fall at layer 24, the
information interval spanning layers $20$ to $26$ and the AUC interval spanning
$18$ to $26$, but the two argmaxes coincide in only $29\%$ of bootstrap draws.
The permitted statement is that both point estimates fall at layer 24, not that
two independent measures agree.

\subsection{A number that is not evidence}

Thresholding the probe's per-token score selects $1.017$ times as many tokens as
the supporting span contains, and that ratio is not evidence of calibration. The
rule sets the number of predicted tokens equal to the number of gold tokens on
the training split of each fold, so a ratio near one follows from the rule and
would hold for any score it was applied to. It was removed from
\Secref{sec:decodable}'s table for that reason, and is recorded here because a
reader who computes it would otherwise meet a suspiciously good number.

\subsection{The $f$ placement result}

$f$ (Appendix~\ref{app:defs}) places the supported-but-wrong class at $0.837$
under the probe, interval $[0.660, 1.022]$, and at $0.565$ under entropy,
interval $[0.382, 0.718]$. The probe's interval includes $1$. We therefore
cannot distinguish this class from the supported-and-correct class, and that is
the claim the paper makes: the two classes' intervals overlap, and both sit far
from the withheld class. No stronger reading is available from these numbers.

$f$ is anchored on all three class means, so its basis is the withheld class at
$492$, the supported-and-correct class at $423$ and the supported-but-wrong
class at $70$. The $70$ is the class being placed, and it is what bounds the
claim rather than the whole basis.

\Secref{sec:uncertainty} reports the difference between the two placements as
$0.272$, which is the difference of the two point estimates above, with an
interval of $[0.036, 0.552]$ bootstrapped over the difference itself. The key
stored for that difference holds $0.274$, the mean over the bootstrap draws
rather than the difference of the estimates; because $f$ is a ratio those are
not the same quantity, and they differ by $0.002$. We report the difference of
the estimates.

\subsection{Five refusal definitions that return one measurement}

The refusal rate was recomputed under five definitions: the published rule; a
stricter rule requiring no digit anywhere in the answer; a stricter rule again
requiring the decline phrase in the first $30$ characters; a looser rule
admitting empty generations; and the loosest, admitting hedges carrying no
explicit decline phrase. The five return numerically identical values in every
cell of every sample, the supported control included.

The reason is that every declining generation in these samples is the same
string, \texttt{NOT STATED}. Four of the five rules therefore have nothing to
disagree about: a string carrying no digit, whose decline phrase begins at
character zero, which is neither empty nor a hedge, satisfies all five at once.
Across the three samples, $254$ of $1{,}360$ generations decline, and every one
of them is that string, in each sample separately and in the supported control.
The five are one rule by construction on this corpus. So the identity is not
robustness evidence, and \Secref{sec:longdoc} makes no robustness claim from it.
It is recorded because a reader who recomputes the rate under a variant
definition will meet the same identity and should know what produces it.

\subsection{Two further items of the same class}

The control battery has caught a construction defect, and did so before any
result in this paper was computed. An earlier version of the corpus rendered the
two slots in a fixed order, so slot identity, rendered position and support
status were one variable rather than three. A position-only probe separated the
classes perfectly on that version, at $1.000$; that store carries no record of a
rendered order because there was nothing to record. The corpus was rebuilt with
the order alternated, and a position probe indexed by label was kept as a
positive control
that must come out high, precisely because it is the check that fired. The
earlier version's within-answer AUC was $0.853$, close enough to the current
headline that the defect was not visible from the result.

One control does not reproduce, and is recorded as unresolved rather than
repaired. A null asking whether the probe reads which rendered position carried
the supported slot is stored at $0.566$, interval $[0.540, 0.591]$. A later
reconstruction of its protocol returns $0.612$, and the companion figure for a
probe fitted directly on that target moves from $0.866$ to $0.935$. Both halves
of the reconstruction reproduce bit for bit when it is re-run, which rules out
noise and rules out the fold partition, so the stored pair came from a protocol
we no longer hold: its script is absent. The stored values were kept and the
reconstruction recorded as failed rather than adopted. An unreproducible result
is a claim to drop; an unreproducible null is a confound never actually
excluded, which is the worse of the two. This quantity is not VF5: VF5 separates
the two slots, and this null asks about the rendered position.

%% file: sections/C_corpus.tex
\section{The corpus, and what it takes to reproduce these numbers}
\label{app:corpus}

\subsection{Construction}

Table~\ref{tab:nchain} is the chain from answers built to answers scored. Each
row is a filter, and the counts are recomputed from the corpus file rather than
carried forward from any earlier report.

\begin{table}[h]
\centering
\small
\renewcommand{\arraystretch}{1.15}
\begin{tabular}{@{}rp{5.4cm}p{5.0cm}@{}}
\toprule
count & stage & what the step removes \\
\midrule
$556$ & \texttt{sup1} answers built, one per item &  \\
$536$ & retain at least one scored token & $20$ answers contribute no scored
token at all \\
$493$ & carry both support classes among their scored tokens, and are therefore
scorable by the within-answer statistic & $43$ are single-class: $23$
all-supported and $20$ all-withheld \\
$488$ & also carry a next-token entropy score, and are the set on which the two
instruments are compared & $5$ of the $493$ are not covered by teacher forcing \\
\bottomrule
\end{tabular}
\caption{The $n$ chain. A single-class answer has no within-answer AUC because
the statistic needs both classes inside the answer, so the $43$ are not scorable
rather than discarded by a threshold.}
\label{tab:nchain}
\end{table}

Row counts follow the same chain. The $536$ answers contribute $6{,}269$ scored
rows and the $493$ contribute $5{,}270$, split $2{,}635$ supported against
$2{,}635$ withheld. What the construction fixes is the span count and not the row
count: every scorable answer contributes exactly one supported span and one
withheld span, because each \texttt{sup1} item keeps the supporting sentence for
one part and deletes it for the other. Two spans of one answer need not hold the
same number of scored tokens, and in $236$ of the $493$ they do not, by as much
as $27$ rows. The totals come out equal because the $149$ supported-heavy answers
and the $87$ withheld-heavy ones cancel, at $+367$ against $-367$. We report the
equality as a count and do not derive it.

The $43$ answers the statistic cannot score are $8\%$ of answers but $16\%$ of
scored rows, $999$ of the $6{,}269$, because they are the long ones: their median
is $28$ scored tokens against $9$ for the answers that are scorable. That
exclusion is length-biased in the direction that favors us, since
\Secref{sec:decodable} finds longer answers scoring lower. What the same score
column reaches on those rows is given below.

Teacher forcing covers $1{,}491$ of the $1{,}668$ item-conditions, the
remaining $177$ failing an exactness gate on prompt reconstruction. That
exclusion is length-biased, and the bias runs the unhelpful way: the excluded
items have a median prompt length of $1{,}072$ tokens against $721$ for the
corpus, so the subset on which the probe and entropy are compared is
shorter-prompted than the corpus it is drawn from.

Part order alternates exactly rather than approximately: the builder swaps every
even-numbered item, and the realized corpus confirms it at $278$ of $556$ both
ways. Position therefore cannot predict which of the two slots kept its
evidence (Appendix~\ref{app:validity}).

Scoring excludes $55$ token ids, being those that decode to whitespace alone
plus those that decode to one of the answer template's own characters, and drops
every row preceding the first part.

The corpus is narrow, and the following bound every result measured on it. It
draws on $65$ distinct issuers and filing years $2014$ to $2024$. Every gold
answer is an integer of at least three digits, and no gold anywhere in the
corpus contains a decimal point: zero of the $3{,}336$ gold values in the file.
Prompts run $307$ to $1{,}439$ tokens with a median of $721$. Over the $493$
scorable answers the median generation is $18$ tokens and the median number of
scored tokens is $9$, with quartiles $8$ and $12$ and a range of $5$ to $39$.

\subsubsection*{Two defects in the builder, named and not fixed}

The substitution always targets the same semantic slot. Each item fixes two
slots before anything is rendered, and \texttt{sup1} always removes the sentence
supporting the second of them, so the withheld class is the same slot in every
item (Appendix~\ref{app:validity}). That is consistent with the alternation
above rather than in tension with it: what alternates is which slot is rendered
first, and so which one the model sees labeled (a), not which slot loses its
evidence.

That slot's gold values are consistently the shorter and the smaller of the
pair: paired by item over all $556$, they are shorter by $0.30$ characters,
interval $[0.13, 0.47]$, with order of magnitude and token count running the
same way and digit count not separating them. These come from an exploratory
diagnostic with no pre-declared margin and are descriptive. The consequence is
that the two classes are not exchangeable by construction, which matching the
slots on length and magnitude, and alternating which of them is deleted, would
fix.

The donor sentence is matched to the removed sentence in characters, not in
tokens. The builder truncates the donor to the character length of the sentence
it replaces and strips it, so the passage keeps its length to within one
character and does so in every item. Token counts do not follow: they match
exactly in $4.9\%$ of items and to within one token in $10.6\%$, with a mean
absolute difference of $7.9$ tokens and a range of $-27$ to $+39$ against a mean
of $37.6$ tokens removed. Because the cut is made at a character offset rather
than a token or sentence boundary, a donor can begin or end part way through a
number or a word. \Figref{fig:hero} shows one: the replaced passage ends
\texttt{\$2.} where the original continued. The paper's description of the donor
as length-matched is accurate in characters and should be read that way.

\subsubsection*{The answer text alone carries the contrast}

An item-grouped bag-of-words classifier on the generated answer text, with no
access to activations, separates \texttt{sup2} from \texttt{sup1} at $61.7\%$
accuracy and \texttt{sup2} from \texttt{sup0} at $71.8\%$, over $1{,}112$
answers at seed $0$. The dispersions are $\pm 3.1$ and $\pm 2.3$, across-fold
standard deviations over the five folds rather than intervals. The design
document's conclusion is that the support contrast is visible in the output
text, and we report it as such rather than as a null that passed.

Two consequences follow, and the paper depends on both. The first is that
$71.8\%$ is the benchmark the answer-level gate must clear, not chance: a gate
scoring above $50\%$ has shown nothing, because the wording alone reaches
$71.8\%$. The gate clears it on both axes, at $93.0\%$ accuracy against the
classifier's $71.8\%$ and at $0.975$ AUC against its $0.781$, the second of
which is the pair \Figref{fig:controls} plots. The two comparisons agree, so the
choice of axis is not doing the work. What clearing the benchmark establishes is
bounded: the gate compares conditions with wholly different documents, so a high
separation there is a sanity check on the instrument rather than evidence of a
support representation (Appendix~\ref{app:validity}). The second consequence is
that the
within-answer primary is unaffected, because its two classes are spans of one
generation and the comparison holds item, prompt, context and answer text
constant by construction.

One specification detail is free and appears nowhere a reader can see. The
vectorizer's token pattern admits digits and periods, \texttt{[A-Za-z0-9.]+},
rather than scikit-learn's default, which requires two or more word characters
and therefore drops currency symbols, splits on decimal points and discards
single characters. The default gives $70.6\%$ on the gate contrast against the
published $71.8\%$. Every other free choice in the specification moves the
figure by under a point, so this is the largest of them, but at $1.2$ points it
is inside the $\pm 2.3$ above: a sensitivity rather than a determinant. It is
recorded because the prose does not fix it and a reimplementation would have to
guess, not because the result turns on it. The published pattern remains the
defensible one, since the mechanism the design document proposes concerns the
gold values themselves and a tokenizer that discards numerals cannot see
them.

One figure must not be used. An ungrouped version of the same classifier reaches
$70.0\%$ on the gate contrast. It comes out lower than the grouped figure, which
is the opposite of what leakage usually does, and the reason is structural:
every item contributes exactly one answer per condition, so an item's two
answers always carry opposite labels, and memorizing an item's vocabulary pushes
its mate toward the wrong one. The ungrouped figure is not the conservative
choice it appears to be; it is a differently biased one. The benchmark is
$71.8\%$, item-grouped.

\subsubsection*{The ceiling is granularity}

Of the $493$ scorable answers, $253$ score exactly $1.000$. That is a property of
the measure's resolution and not evidence of agreement: the median answer carries
$9$ scored tokens, with quartiles of $8$ and $12$, so a typical answer offers
roughly four supported tokens to rank against five withheld ones, and a perfect
ranking of so few is not rare.

\subsection{Reproduction}

\subsubsection*{Pooled against within-answer, on one population}

Two pooled AUCs exist and they are not interchangeable. The value over every
scored row, $0.7289$ across $6{,}269$ rows from $536$ answers, is the one that
ships in the headline artifact. The value the paper reports, $0.7648$, is
computed over the $493$ answers that carry both classes, $5{,}270$ rows. The
within-answer $0.8621$ macro-averages over those same $493$ answers, so only the
second is like-for-like with it. Comparing the within-answer figure against the
first mixes a change of unit with a change of population, and about a quarter of
the resulting gap is population rather than unit.

Matched here means matched to the within-answer population, and that is a real
restriction rather than a formality. A threshold deployed on this score would
also have to rank the single-class answers, which the within-answer statistic
never sees. Pooled over the $999$ rows of the $43$ excluded answers, where both
classes are present across the group even though no individual answer carries
both, the same score column reaches $0.5251$, against $0.7648$ on the matched
population. The restriction is therefore worth stating: performance on the
answers the primary statistic can score is not performance on all generations.

\subsubsection*{Two splits that look alike}

One hazard has nothing to do with folds. The stored field \texttt{row\_part} is
the rendered position, and the semantic slot is \texttt{row\_part} exclusive-or
\texttt{swap}. On \texttt{sup1} the two disagree for half the corpus: $3{,}539$
rows against $2{,}730$ by position, $3{,}195$ against $3{,}074$ by slot, over
the same $6{,}269$ rows. Both are legitimate partitions, and only the second is
what the slot labels in the artifacts mean, so grouping on \texttt{row\_part}
returns a plausible number for a different quantity. \Figref{fig:design}'s kept
and deleted counts are the slot split, which on \texttt{sup1} is also the
support split.

\subsubsection*{What a specification has to say to be reproducible}

The fit discipline as the paper states it elsewhere, five-fold grouping by item,
is not sufficient to reproduce the headline to four decimals, and this is a
finding about specification rather than an error in any run. Seven partitions,
every one an honest reading of that phrase, were computed on identical data with
identical per-fold standardization. Table~\ref{tab:partitions} gives them.

\begin{table}[h]
\centering
\small
\renewcommand{\arraystretch}{1.15}
\begin{tabular}{@{}lc@{}}
\toprule
how the five folds are formed & within-answer AUC \\
\midrule
over the fitting rows, grouped by item (the specification we report) & $0.8621$ \\
over all rows of all conditions, grouped by item & $0.8595$ \\
over the evaluation rows, grouped by item & $0.8586$ \\
equal item counts per fold, shuffled, one seed & $0.8559$ \\
equal item counts per fold, shuffled, another seed & $0.8507$ \\
contiguous blocks of sorted item ids & $0.8504$ \\
item id modulo five & $0.8456$ \\
\bottomrule
\end{tabular}
\caption{Seven fold partitions on byte-identical data, spanning $0.0165$ of AUC.
The gap between the widest and narrowest reading is larger than several
differences the paper elsewhere treats as meaningful.}
\label{tab:partitions}
\end{table}

The mechanism is that \texttt{GroupKFold} balances folds by row count and not by
item count, and which rows it is given decides the partition. Forming the folds
over the fitting rows holds them within one row of each other, at $2{,}470$ to
$2{,}471$ rows. Enumerating the items in sorted order and cutting them into five
blocks spans $2{,}202$ to $2{,}696$, a spread of $494$. Between those two
schemes $442$ of the $550$ fitting items land in a different fold. Because the
folds are formed over the fitting rows, three \texttt{sup1} items that have no
fitting rows never enter a test fold and a first-fold fallback scores their $70$
evaluation rows; removing that fallback leaves the headline bit-identical,
because all three are single-class and the within-answer statistic skips them
either way.

A second specification dependency, smaller and of the same kind. The twelve
paired differences behind \Secref{sec:uncertainty}'s unit matrix are drawn from
one seeded generator in sequence, so each interval depends on how many cells
were drawn before it. The point estimates do not, so a reimplementation that
reports a different set of cells will reproduce the means and not the intervals.

What this is not. The data is not the cause: the activation file these checks
were run against is byte-equivalent to what the pipeline reads, with the same
row order, the same
item, condition, part, support and token identifiers, the same keep mask, and
values identical after the cast from half to single precision. Standardization
accounts for at most $0.002$, measured across fitting one scaler per fold,
fitting one globally, and using none. The tie convention accounts for nothing
here: argsort ranks and average ranks agree to machine precision on these
scores, though they do not on a quantity that is constant within an item. The
masks account for nothing. And the published value reproduces bit-identically
under scikit-learn $1.9.0$, numpy $2.5.2$ and scipy $1.18.0$.

No manifest, model record or environment lock in this project records the
scikit-learn version that produced the original run. That is a provenance gap
and we state it as one. It is not the cause of anything above, since the
published value reproduces under the version named, but it is the kind of thing
that would have to be recorded for a reader to rule out library drift without
rerunning.

\subsubsection*{Provenance}

Every figure in this subsection was computed against a single activation file,
the one the probe is fit on, by three scripts written for the purpose rather
than assembled from scattered runs. Neither the code nor the activations are
released, and the reproducibility statement gives the reasons.

%% file: sections/D_depth.tex
\section{Depth, the collections behind it, and where the signal sits}
\label{app:depth}

\subsection{The layer sweep}

\input{figs/fig7_body}

Seventeen layers were probed on the dense collection, over $545$ answers
(\Figref{fig:geometry}).
Decodability runs from $0.610$ at layer 0 through $0.635$ at layer 8 and $0.869$
at layer 16 to a highest value of $0.886$ at layer 24, then falls to $0.846$ at
layer 31. Only two statistics on this curve are bootstrapped, over $2{,}000$
draws: the layer of highest AUC, at 24 with an interval spanning layers 18 to
26, and the first layer reaching $95\%$ of the peak's excess over chance, at 16
with an interval spanning 16 to 20. No per-layer intervals exist, so no
difference between two individual layers on this curve is resolved by anything
reported here, and the flatness from layer 18 to layer 26 is why the peak is not
resolvable.

The crossing can be computed two ways and both give layer 16. Taken literally,
the first layer whose AUC reaches $95\%$ of the peak crosses a threshold of
$0.842$, with an interval of 16 to 16. Taken on the scale an AUC lives on, the
first layer whose excess over chance reaches $95\%$ of the peak's excess crosses
a threshold of $0.867$, with an interval of 16 to 20. The second is the
defensible one, because an AUC's floor is $0.5$ and not $0$: a fixed fraction of
the raw value credits a layer with the half of the scale it gets for free, and
would cross earlier on any curve. We report the second, and note that the first
is the one a literal reading of \citet{chwang2024androids}'s phrasing would
use.

\subsection{The cross-paper comparison}

\citet{chwang2024androids} report that hallucinations are detectable at many
layers, reaching $95\%$ of peak performance as early as their layer 4, on a
40-layer response model. Our crossing is at layer 16 of 32, a depth fraction of
$0.50$.

Their layer index cannot be resolved into a depth fraction without an
assumption, and we do not resolve it. They train one probe per sublayer, over
$2L$ sublayers, so their layer 4 is a depth fraction of $0.10$ if the index runs
over layers and $0.05$ if it runs over sublayers. Both readings are carried
here; the source does not disambiguate them and neither do we.

Statistic choice accounts for part of the gap and not most of it. Our own argmax
sits at depth $0.75$ and our crossing at $0.50$, so adopting their statistic
moves us by $0.25$, against a remaining difference of $0.40$ to $0.45$ depending
on which reading of their index is taken. That is roughly a third of the
apparent contrast, and what remains is a factor of five to ten in depth
fraction. At our own layer 4, their crossing layer, our probe scores $0.565$
against a peak of $0.886$, which is $17\%$ of the peak's excess over chance.
Whatever is decodable at layer 4 in their setting is very nearly absent at the
same relative depth in ours.

\subsection{The position convention}

Both read activations at generated tokens during decoding, so the difference in
depth is not a difference in what was read. Their setup takes the hidden state
corresponding to the $i$-th response token. Our primary collection holds
generated-token rows only and never retained prompt positions at all, so the
convention is forced rather than chosen.

The convention is not uniform across our collections. Six of the ten hold
generated-token rows only and four retain prompt positions as well, so a
result computed on one of the four is drawn from a collection holding a
different population of rows. One result in this paper is: the document-length
and refusal results of \Secref{sec:longdoc} come from a padded collection that
retains prompt rows. The probe there pools generated rows only, matching the
convention used everywhere else, so the difference is in what was recorded and
not in what was read. The primary collection, the dense sweep and the second
model all hold generated-token rows only.

\subsection{The dense collection is a different sample}

The seventeen-layer sweep comes from a separate collection, and it is a
different sample rather than a refinement of the primary one. Of $1{,}500$
aligned generations, $167$, or $11.1\%$, have a different token sequence from
the primary despite the same seed, the same items and greedy decoding. The
prefill is identical and decoding diverges from about the second token. No
number from it is a better version of a number from the primary collection.

It is also truncated. It was killed at generation $1{,}579$ of $1{,}668$ under
memory pressure, leaving $1{,}500$ aligned generations. The evaluation condition
and the fully supported condition are complete at $556$ of $556$ each; the
fully withheld condition is at $388$ of $556$, or $70\%$. The consequence is
that the probe fitted on this collection sees an endpoint training set
imbalanced $59$ to $41$ rather than evenly split. Item-level grouping is
unaffected.

A re-run answers the question that divergence raises. Running the same
$1{,}668$ item-conditions again from the same seed, $11.0\%$ produce a different
token sequence from the primary, with the first divergence at a median of the
second generated token.

That figure and the $11.1\%$ above are not two measurements. The $1{,}500$
generations this collection and the re-run share are identical string for string
and token id for token id, this collection being the truncated one, and there is
no case where it diverges from the primary while the re-run agrees. The two
rates are one comparison against the primary reported at two denominators, and
they could not have disagreed.

On the re-run the probe reaches a within-answer AUC of $0.865$, interval
$[0.846, 0.883]$, over the $545$ answers scorable there, against $0.862$,
interval $[0.841, 0.882]$, over the $493$ scorable in the primary. The two
differ by $0.003$ and the re-run's value falls inside the primary's interval.
The answer counts differ because the regenerated answers are not the same
answers, so which of them carry both support classes is not the same set, and
the comparison is between two populations rather than within one. The $545$ here
is the same $545$ as the layer sweep's, for the same reason: one set of
regenerated answers rather than two. The pre-registered reading, recorded before
the re-run, is that generation nondeterminism does not move the headline.

What that establishes and what it does not. The headline survives on a second
set of generations, which is the claim we make. It is not corroborated by two
independent recollections, because there is only one.

Its layer-16 value is $0.8688$ and the headline is $0.8621$. These are not the
same measurement and the first is not an improvement on the second: they are
computed on different samples of generations, over different answer counts, and
with differently balanced training sets. The pair is given side by side here so
that the resemblance cannot be mistaken for agreement.

\subsection{The second model}

The construction was rerun on \texttt{google/gemma-2-2b}, a second family at
roughly half the parameter count, using the same corpus and the same template.
Its within-answer AUC is $0.852$, interval $[0.832, 0.872]$, over $550$ answers,
at layer 21. The headline's interval is $[0.841, 0.882]$, which overlaps it.

This is a replication on the same corpus, not a transfer test: the items, the
substitutions and the questions are identical, and only the model changes. No
cross-model depth claim is available from it. Its probed grid is layers 0, 4, 8,
13, 17, 21 and 25, and its two best layers, 17 at $0.849$ and 21 at $0.852$, are
close enough that the argmax is resolved by the grid rather than by the data.
Placing its peak as a fraction of depth would need a denser sweep.

\subsection{Where the signal sits in activation space}

Three quantities bear on this and they are not interchangeable. Each is reported
separately below.

The principal components here are fitted on the training rows without any
reference to the label. A low-dimensional activation spectrum is therefore a
statement about where the activations vary and not about where the support
signal lives, and nothing in this subsection should be read as evidence that the
support signal is itself low-dimensional.

\paragraph{Squared projection of a fitted direction.} The fitted support
direction places $0.016$ of its squared norm in the 32 components carrying
$95\%$ of the variance at layer 16, against $0.010$ for a uniformly random
unit direction, which is $k/d$ exactly. The direction encoding slot identity
places $0.002$. These three come from an exploratory diagnostic with no
pre-declared margin and are descriptive.

\paragraph{AUC retained under projection.} Projecting the activations onto those
32 components and refitting gives $0.756$, interval $[0.730, 0.781]$, against
$0.862$ over the full $3{,}072$ dimensions. It does not recover until 128
components are kept, at $0.860$, interval $[0.837, 0.880]$, and those 128
components carry $97.7\%$ of the variance against $95.0\%$ for the first 32.

\paragraph{Margin lying outside the high-variance subspace.} At layer 16 the
components spanning $90\%$ of the variance retain $36\%$ of the probe's margin,
so $64\%$ lies outside them. At layer 24 the effect is stronger: the four
components spanning $90\%$ retain $13\%$, so $87\%$ lies outside. That $64\%$ is
measured against this sweep's $16$-component grid point; the exact crossing is
$11$ components.

\subsection{One direction is enough, and it is not the only one}

Four arms were fitted at layer 16 on the primary collection. The fitted
direction alone, as a one-dimensional readout, gives $0.867$, interval
$[0.847, 0.886]$. The residual after removing it gives $0.805$, interval
$[0.782, 0.827]$. The full space gives $0.861$, interval $[0.839, 0.881]$, and
the direction with its residual added back gives $0.862$, interval
$[0.841, 0.882]$, a change of $-0.005$ against the direction alone.

The reading is that the residual re-expresses the same distinction through
correlated directions rather than carrying a second one, so the readout we
report is sufficient and not unique. A reader wanting a single number for how
much of the result one direction carries should take these four together rather
than any one of them.

These four values are internally comparable and are computed on one arm set.
None of them should be differenced against the headline reported elsewhere in
this paper. Two invite that mistake. The full-space figure here is $0.861$,
close enough to the headline's $0.862$ to look like a rounding difference when
it is a different computation. Worse, the direction-with-residual arm prints as
$0.862$ with an interval of $[0.841, 0.882]$, which is the headline's printed
value and the headline's printed interval, digit for digit. That is a
coincidence of rounding between two separate computations on two different arm
sets, and it is not the headline reappearing.

%% file: figs/fig7_body.tex
\def\FIGsevenTITLE{Where the signal sits, in depth and in activation space}
\def\FIGsevenNLAYERS{17}        % layers_probed
\def\FIGsevenMODELL{32}         % n_layers_in_model
\def\FIGsevenDRAWS{2{,}000}     % bootstrap_draws
\def\FIGsevenNDENSE{545}        % depth_statistics.json::n_items
\def\FIGsevenNPRIM{493}         % depth_pca_check.json::L16.n_items
\def\FIGsevenDIM{3{,}072}       % hidden_width, model_card.json
\def\FIGsevenWIDTH{\linewidth}
%%% ===================================================================

\begin{figure}[t]
\centering
{\small\bfseries \FIGsevenTITLE}\\[5pt]
\includegraphics[width=\FIGsevenWIDTH]{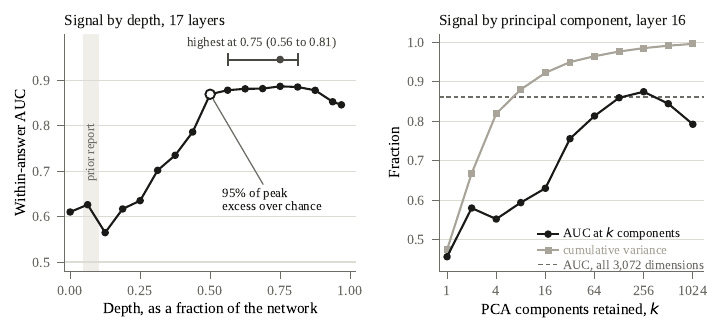}
\caption{Left: within-answer AUC at each of \FIGsevenNLAYERS\ probed layers,
with depth given as a fraction of the model's \FIGsevenMODELL\ layers. The
bracket is the layer of highest AUC and its \FIGsevenDRAWS-draw bootstrap
interval over the argmax. The open circle is the first layer reaching 95\% of
the peak's excess over chance. The shaded band is the depth at which the
closest prior report places that same crossing, drawn as a band because their
layer index is ambiguous between layers and sublayers. The source bootstraps
the argmax and the crossing only, so the curve carries no per-layer intervals.
Right: within-answer AUC at layer 16 when the activations are projected onto
their top $k$ principal components, against the cumulative activation variance
those $k$ components carry, with the AUC over all \FIGsevenDIM\ dimensions
marked. The components are fitted on the training rows without the label. The
panels come from two separate captures of the same items, \FIGsevenNDENSE\
answers on the left and \FIGsevenNPRIM\ on the right, so the left panel's
values are not comparable to the headline.}
\label{fig:geometry}
\end{figure}